\documentclass[letterpaper, 10 pt, conference]{ieeeconf}

\IEEEoverridecommandlockouts

\newif\ifsubmission
\submissionfalse

\usepackage{epsfig}
\usepackage[T1]{fontenc}
\usepackage{mathptmx}
\usepackage{times}
\usepackage{amsmath}
\usepackage{amssymb}
\usepackage[table]{xcolor}
\usepackage{graphicx}
\usepackage{comment}

\usepackage[most]{tcolorbox}
\usepackage{booktabs}
\usepackage{multirow}
\usepackage{tabularx}
\usepackage{adjustbox}

\usepackage{xurl}
\usepackage{microtype}
\usepackage{cite}

\definecolor{refblue}{RGB}{25,75,140}
\definecolor{citegreen}{RGB}{20,105,80}
\definecolor{urlpurple}{RGB}{105,60,135}

\newcommand{\std}[1]{\,{\scriptsize\ensuremath{\pm #1}}}

\makeatletter
\let\NAT@parse\undefined
\makeatother

\usepackage[
    final,
    hypertexnames=false,
    colorlinks=true,
    linkcolor=refblue,
    citecolor=citegreen,
    urlcolor=urlpurple
]{hyperref}

\usepackage[
    nameinlink,
    capitalise,
    noabbrev
]{cleveref}

\newcommand{\avgcell}[1]{\cellcolor{gray!8}{#1}}
\newcommand{\overallcell}[1]{\cellcolor{gray!12}{#1}}

\usepackage{algorithm,algpseudocode}

\title{\LARGE \bf
Adaptive Sensing for Cooperative Multi-Agent Reinforcement Learning
}

\ifsubmission
    \author{Anonymous Author(s)}
\else
    \author{Sehyeok Kang$^{1}$ and Se-Young Yun$^{1}$%
    \thanks{$^{1}$ Kim Jaechul Graduate School of AI, Korea Advanced Institute of Science and Technology (KAIST), Seoul 02455, South Korea, \texttt{\{kangsehyeok0329, yunseyoung\}@kaist.ac.kr}}%
    }
\fi

\begin{document}

\maketitle
\thispagestyle{empty}
\pagestyle{empty}

\begin{abstract}

In many reinforcement learning settings, observations are treated as fixed inputs provided by the environment. However, embodied agents can often control how they acquire information, requiring them to determine both how to act and what to observe. This challenge becomes more pronounced in multi-agent systems, where agents must adapt their sensing decisions to local situations and roles while coordinating toward a shared objective. To formalize active sensing in such cooperative settings, we introduce Sensing Control for Optimized Perception and Execution in MARL (SCOPE), a cooperative multi-agent active sensing formulation in which each agent selects a task action that affects the environment and a sensing action that determines its subsequent observation. In environments formulated under SCOPE, sensing influences task performance only indirectly through future observations, making credit assignment for sensing decisions challenging. We therefore propose Counterfactual Adaptive Sensing Assignment (CASA), which separates task and sensing policies and introduces a sensing-specific critic. CASA assigns sensing-specific credit by counterfactually comparing the selected sensing mode with alternative modes under the same local context. Experiments on SCOPE-formulated variants of cooperative MARL benchmarks show that CASA consistently outperforms fixed, random, and learned sensing baselines. Additional analyses and real-robot experiments show that the sensing policy adapts to task contexts and agent roles, demonstrating successful sim-to-real transfer.

\end{abstract}

\section{Introduction}

Observation plays a central role in reinforcement learning (RL), especially under partial observability, where agents must act based on incomplete, noisy, or locally restricted information. In many RL settings, observations are treated as passive inputs provided by the environment, and the learning problem focuses primarily on what action should be taken given the current observation. However, many real-world robotic and embodied systems can actively control how they acquire information by adjusting sensing range or field of view. Such choices can involve a trade-off between information coverage and observation quality, making sensing an adaptive decision rather than a fixed part of the environment.

\begin{figure}[t]
    \centering
    \includegraphics[width=0.95\linewidth]{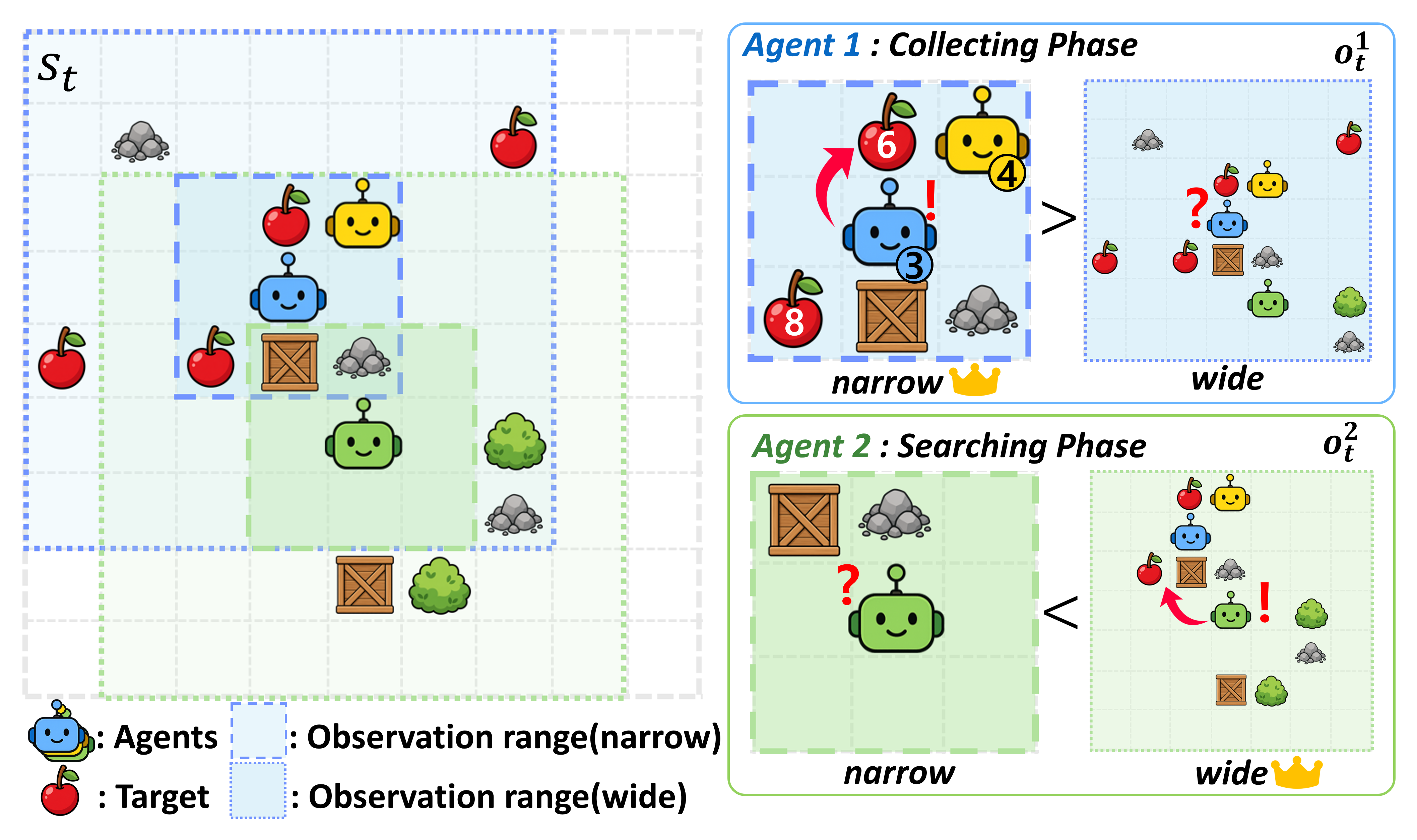}
    \caption{\textbf{Example of adaptive sensing in cooperative MARL.} Agent 1 benefits from narrow sensing during food collection, as observing too many food candidates can make target selection ambiguous. In contrast, Agent 2 benefits from wide sensing during exploration, since narrow sensing provides insufficient information for effective decision-making. This illustrates the need to adapt sensing ranges to the agent's current situation.}
    \label{fig:intro_1}
\end{figure}

This challenge becomes more pronounced in multi-agent systems, where different agents may require different information depending on their local situations and roles while cooperating toward a shared objective. As illustrated in Fig.~\ref{fig:intro_1}, an agent performing a nearby task may benefit from narrow sensing that provides detailed local information, whereas an agent searching for a target may require wide sensing to cover a larger area. Thus, effective cooperative behavior requires agents to adapt their sensing decisions over time rather than relying on a fixed sensing configuration shared across agents.

Existing work has explored active sensing in single-agent settings by separating motor actions from sensory actions~\cite{activevisionRL}, allowing an agent to learn both how to act and how to control its observation process. In multi-agent settings, however, active perception has mainly taken two forms. First, in perception-centric tasks, information acquisition itself is the primary objective, and agents choose actions to improve estimation or perception~\cite{lauri2020multi,shi2025imas,ci2023proactive}. Second, in exploration and monitoring tasks, sensing is coupled with physical motion or viewpoint control, such that changing position, heading, or camera orientation also changes the resulting observation~\cite{lee2026cooperative,chiun2025marvel,yu2022maans}. These formulations do not explicitly separate task actions from sensing actions as distinct decisions that agents jointly optimize during cooperative task execution.

In this work, we introduce \textbf{SCOPE}, \textbf{S}ensing \textbf{C}ontrol for \textbf{O}ptimized \textbf{P}erception and \textbf{E}xecution in MARL, a formulation of active sensing in cooperative MARL. In SCOPE, each agent selects both a task action and a sensing action at every timestep. The task action affects environment transitions and task execution, such as moving, attacking, loading, or catching, whereas the sensing action determines the observation available to the agent at the next timestep. Unlike standard MARL with environment-defined observations, SCOPE requires agents to jointly learn what to observe and how to act. This introduces a key learning challenge because sensing affects task performance only indirectly through subsequent observations and decisions, making its contribution difficult to evaluate using task-action credit.

To address this challenge, we propose \textbf{CASA},
\textbf{C}ounterfactual \textbf{A}daptive \textbf{S}ensing \textbf{A}ssignment.
CASA separates task and sensing policies and introduces a sensing-specific critic to evaluate the utility of sensing decisions. To train the sensing policy, CASA assigns sensing-specific credit by counterfactually comparing the selected sensing mode with alternative modes under the same local context. This enables agents to learn situation-dependent sensing strategies from the shared task objective.

We instantiate SCOPE in cooperative MARL benchmarks by introducing adaptive sensing decisions into partially observable tasks. We evaluate CASA across multiple sensing conditions and analyze whether its sensing behavior adapts to task situations and agent roles. Beyond simulated benchmarks, we further validate the learned policy in JaxRobotarium and through physical multi-robot experiments in Robotarium.

\section{Related Work}
\label{sec:related_work}

\subsection{Active Sensing in Reinforcement Learning}

Active sensing allows an agent to control the observations used for subsequent decisions. ActiveVision-RL introduces SUGARL, which separates motor and sensory policies and jointly trains them using an intrinsic sensorimotor reward~\cite{activevisionRL}. Recent robotic manipulation studies similarly learn camera viewpoints or information-gathering behaviors together with task actions~\cite{wang2025observethenact,hu2025aawr}. These studies demonstrate the benefit of task-driven sensing, but primarily focus on single-agent settings. In contrast, SCOPE formalizes active sensing in cooperative MARL, where each agent selects task and sensing actions, and CASA assigns sensing-specific credit based on their delayed contribution to the shared task objective.

\subsection{Active Sensing in Multi-Agent Systems}

Multi-agent active sensing has mainly taken two forms. In perception-centric tasks, information acquisition itself is the primary objective, including hidden-state estimation, sensor selection, and collaborative camera control~\cite{lauri2020multi,shi2025imas,ci2023proactive}. In exploration and monitoring tasks, sensing is coupled with physical motion or viewpoint control, such that robot position, heading, or camera orientation directly changes the resulting observation~\cite{lee2026cooperative,chiun2025marvel,yu2022maans}. These formulations do not explicitly separate task actions from sensing actions as distinct decisions during cooperative task execution. DSR directly considers sight-range selection in MARL, but selects the sensing range at the beginning of each episode and keeps it fixed during execution~\cite{liao2025dsr}. In contrast, SCOPE allows each agent to select its sensing mode at every timestep, enabling sensing decisions to adapt to its current task situation.

\section{Problem Formulation}
\label{sec:problem}

We formalize SCOPE as a cooperative Dec-POMDP with explicit sensing actions. Unlike standard cooperative MARL with environment-defined observations, each agent in SCOPE selects both a task action and a sensing action. The task action affects the environment transition and team reward, whereas the sensing action determines the agent's observation at the next timestep. We define SCOPE as
\begin{equation}
\mathcal{M}
=
\langle
\mathcal{N},
\mathcal{S},
\{\mathcal{A}^{i}\}_{i\in\mathcal{N}},
\{\mathcal{Z}^{i}\}_{i\in\mathcal{N}},
P,
R,
\{\mathcal{O}^{i}\}_{i\in\mathcal{N}},
\gamma
\rangle .
\end{equation}

Here, $\mathcal{N}=\{1,\dots,n\}$ is the set of agents, $\mathcal{S}$ is the global state space, $\mathcal{A}^{i}$ and $\mathcal{Z}^{i}$ are the task-action and sensing-action spaces of agent $i$, respectively, $P$ is the transition function, $R$ is the shared team reward, $\mathcal{O}^{i}$ is the observation function of agent $i$, and $\gamma \in [0,1)$ is the discount factor.

At each timestep $t$, agent $i$ selects a local decision
$u_t^{i}=(a_t^{i},z_t^{i})$, where
$a_t^{i}\in\mathcal{A}^{i}$ is the task action and
$z_t^{i}\in\mathcal{Z}^{i}$ is the sensing action. The task action determines the environment transition and reward, where
$\mathbf{a}_t=(a_t^1,\dots,a_t^n)$ denotes the joint task action:
\begin{equation}
s_{t+1} \sim P(\cdot \mid s_t, \mathbf{a}_t),
\quad
r_t = R(s_t, \mathbf{a}_t).
\end{equation}
In contrast, the sensing action determines the next local observation:
\begin{equation}
o_{t+1}^{i} = \mathcal{O}^{i}(s_{t+1}; z_t^{i}).
\end{equation}

The graphical model in Fig.~\ref{fig:method_1} illustrates this dependency structure, where task actions affect the environment transition, while sensing actions determine the subsequent observations. Thus, sensing actions do not directly change the physical state of the environment, but instead affect future decision-making by controlling what information each agent receives.

Each agent acts based on its local action-observation history
$h_t^{i}=(o_0^{i},u_0^{i},o_1^{i},u_1^{i},\dots,o_t^{i})$. A decentralized decision policy maps this history to a distribution over the agent's task and sensing decisions:
\begin{equation}
\pi^{i}(u_t^{i} \mid h_t^{i})
=
\pi^{i}(a_t^{i}, z_t^{i} \mid h_t^{i}).
\end{equation}

The objective maximizes the expected discounted return:

\begin{equation}
J(\boldsymbol{\pi})
=
\mathbb{E}_{\boldsymbol{\pi},P}
\left[
\sum_{t=0}^{\infty}
\gamma^t r_t
\right].
\end{equation}
This objective is shared by all agents, as in standard MARL. The key difference is that agents must learn both which task actions improve team return and which sensing actions acquire useful information for subsequent decisions.

This distinction creates a credit assignment problem for sensing. Since the environment reward is realized through task execution, the return signal reflects the quality of task actions rather than the direct utility of sensing actions. A sensing action affects return only indirectly, by changing the next observation and thereby influencing future task actions. As a result, using the same task-level return to optimize both task and sensing policies can obscure whether performance changes are due to better sensing or better execution.

Crucially, SCOPE is not merely an enlarged-action-space Dec-POMDP: task actions govern transitions, whereas sensing actions shape observations for future decisions.

\section{Method}
\label{sec:method}
\begin{figure*}[!t]
    \centering
    \includegraphics[width=\linewidth]{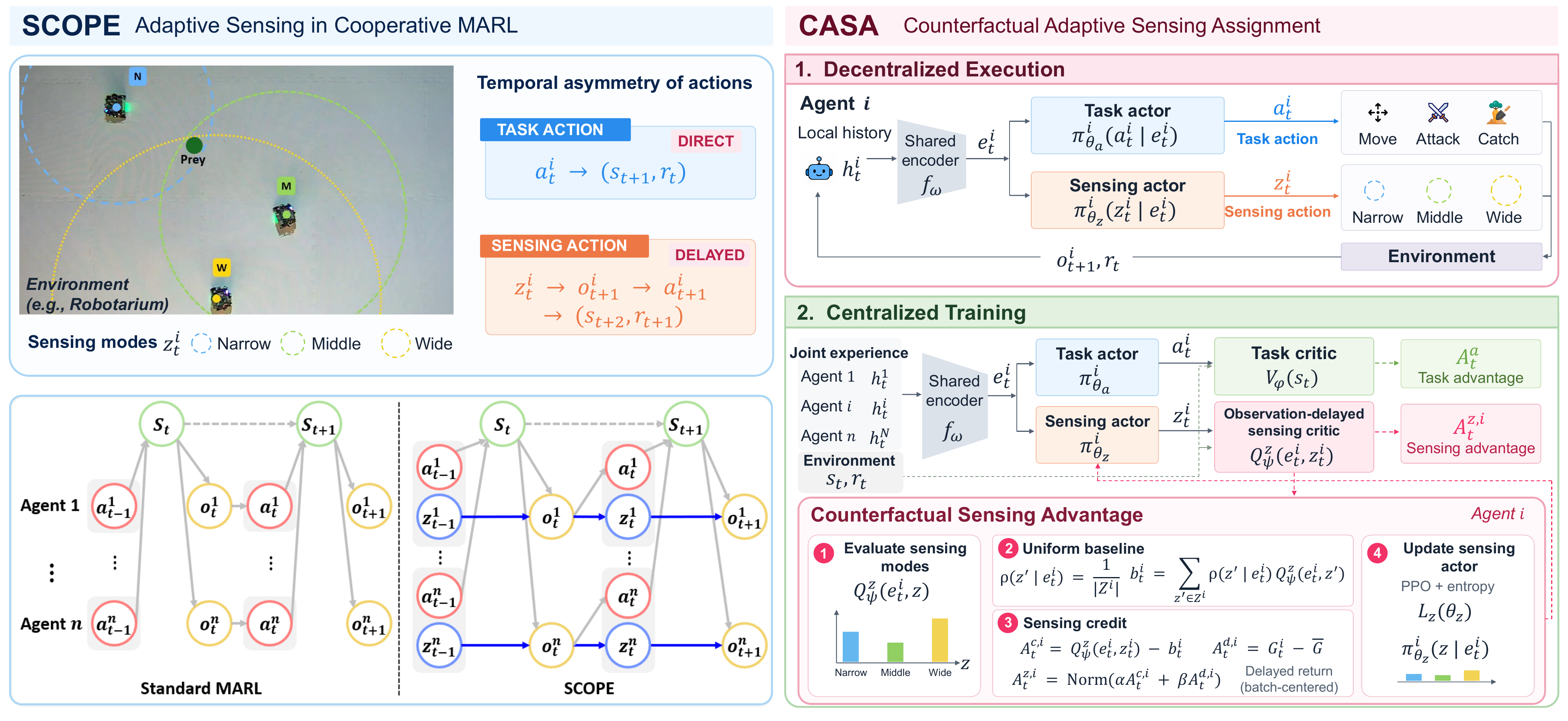}
    \caption{Overview of SCOPE and CASA. \textbf{(Left)}: an example SCOPE environment in which agents select among multiple sensing ranges, together with the graphical model distinguishing task and sensing actions. \textbf{(Right)}: the CASA architecture and its counterfactual sensing credit assignment.}
    \label{fig:method_1}
\end{figure*}

We propose \textbf{CASA}, \textbf{C}ounterfactual \textbf{A}daptive
\textbf{S}ensing \textbf{A}ssignment, for learning adaptive sensing policies
under SCOPE. The key challenge is the temporal asymmetry between task and
sensing decisions. A task action $a_t^{i}$ directly affects the transition
and current reward, whereas a sensing action $z_t^{i}$ affects task
performance through $o_{t+1}^{i}$ and future decisions, requiring distinct
credit signals.

CASA respects this structure by separating task-action and sensing-action
learning. The task policy is optimized with the team return, while the sensing policy
uses an observation-delayed advantage that compares the selected sensing
mode with alternatives. An overview is shown in Fig.~\ref{fig:method_1}.

\subsection{Temporally Consistent Policy Factorization}
\label{sec:method_policy}

Although SCOPE allows a general policy over the joint decision
$(a_t^{i},z_t^{i})$, CASA adopts a factorized policy:
\begin{equation}
\pi_{\theta}^{i}(a_t^{i},z_t^{i} \mid h_t^{i})
=
\pi_{\theta_a}^{i}(a_t^{i} \mid h_t^{i})
\pi_{\theta_z}^{i}(z_t^{i} \mid h_t^{i}),
\end{equation}
where $\pi_{\theta_a}^{i}$ and $\pi_{\theta_z}^{i}$ denote the task-action
and sensing policies of agent $i$, respectively. Both policies share a recurrent history encoder,
$e_t^{i}=f_\omega(h_t^{i})$, and output separate distributions:
\begin{equation}
a_t^{i} \sim \pi_{\theta_a}^{i}(\cdot \mid e_t^{i}),
\qquad
z_t^{i} \sim \pi_{\theta_z}^{i}(\cdot \mid e_t^{i}).
\end{equation}

This factorization reflects the temporal semantics of SCOPE rather than
being only an architectural choice. Since $z_t^{i}$ determines
$o_{t+1}^{i}$, the information acquired by the sensing decision is not
available to the task action at the same timestep. Both decisions are
therefore sampled from the same pre-sensing history $e_t^{i}$, and the
effect of $z_t^{i}$ on task execution is realized only through subsequent
observations.

\subsection{Task-Action Learning}
\label{sec:method_action}

For task-action learning, CASA follows centralized training with
decentralized execution. A centralized value critic estimates the expected
team return from the global state:
\begin{equation}
V_\phi(s_t)
\approx
\mathbb{E}_{\boldsymbol{\pi},P}
\left[
\sum_{k=0}^{\infty}
\gamma^k r_{t+k}
\mid s_t
\right].
\end{equation}
The task-action advantage $A_t^a$ is estimated using generalized advantage
estimation (GAE) \cite{gae}.

The task-action policy ratio is
\begin{equation}
\mu_t^{i}
=
\frac{
\pi_{\theta_a}^{i}(a_t^{i} \mid e_t^{i})
}{
\pi_{\theta_{a,\mathrm{old}}}^{i}(a_t^{i} \mid e_t^{i})
},
\qquad
\bar{\mu}_t^{i}
=
\operatorname{clip}(\mu_t^{i},1-\epsilon,1+\epsilon).
\end{equation}
The policy is optimized using the clipped PPO \cite{ppo} objective:
\begin{equation}
\mathcal{L}_{a}(\theta_a)
=
-
\mathbb{E}_{t,i}
\left[
\min
\left(
\mu_t^{i} A_t^a,
\bar{\mu}_t^{i} A_t^a
\right)
\right].
\end{equation}

This task-level signal is suitable for execution actions, but does not
isolate the utility of sensing decisions, whose influence begins only after
the next observation is acquired.

\subsection{Observation-Delayed Sensing Critic}
\label{sec:method_sensing_critic}

CASA therefore introduces a sensing critic that estimates the delayed
utility of each sensing mode. For agent $i$, the critic predicts the delayed sensing utility as
\begin{equation}
Q_\psi^z(e_t^{i},z)
\approx
\mathbb{E}\!\left[G_t^{i}\mid e_t^{i},z_t^{i}=z\right],
\quad
G_t^{i}
=
\sum_{k=1}^{H}\gamma^{k-1}r_{t+k}.
\label{eq:sensing_critic}
\end{equation}

The support of $G_t^{i}$ starts from $t+1$ by construction. Under SCOPE,
$z_t^{i}$ cannot affect the current reward $r_t$; its earliest effect on
task return occurs through $o_{t+1}^{i}$ and the subsequent task decisions.
Including $r_t$ in the sensing target would therefore assign credit from a
reward that precedes the effect of the sensing decision. Eq.~\eqref{eq:sensing_critic}
instead provides a temporally aligned, truncated estimate of sensing
utility over horizon $H$.

Then, the sensing critic is trained by regression:
\begin{equation}
\mathcal{L}_{Q}(\psi)
=
\mathbb{E}_{t,i}
\left[
\left(
Q_\psi^z(e_t^{i},z_t^{i})
-
G_t^{i}
\right)^2
\right].
\end{equation}

\subsection{Counterfactual Sensing Advantage}
\label{sec:method_counterfactual}

The sensing critic enables CASA to compare the selected sensing mode with
alternative modes while holding the pre-sensing context $e_t^{i}$ fixed.
The counterfactual baseline is \begin{equation}
b_t^{i}
=
\sum_{z' \in \mathcal{Z}^{i}}
\rho(z' \mid e_t^{i})
Q_\psi^z(e_t^{i},z'),
\label{eq14}
\end{equation}
where we use a uniform reference distribution,
$\rho(z' \mid e_t^{i}) = 1/|\mathcal{Z}^{i}|$. Thus, every available
sensing mode contributes equally to the reference value, independently of
the current sensing policy. The counterfactual sensing advantage is
\begin{equation}
A_t^{c,i}
=
Q_\psi^z(e_t^{i},z_t^{i})
-
b_t^{i}.
\end{equation}

This comparison substitutes only the sensing mode while preserving the
same local context. It therefore measures whether the selected mode is
preferable to the available alternatives, providing mode-specific sensing
credit without requiring additional environment transitions.

\subsection{Relative--Realized Sensing Policy Update}
\label{sec:method_sensing_update}

The counterfactual advantage $A_t^{c,i}$ provides \emph{relative} credit:
it evaluates the selected sensing mode against alternative modes under the
same context. CASA additionally retains \emph{realized} trajectory-level
information from the delayed return:
\begin{equation}
A_t^{d,i}
=
G_t^{i}
-
\overline{G},
\end{equation}
where $\overline{G}$ denotes the mean delayed return over the training
batch. While $A_t^{c,i}$ provides mode-specific discrimination through the
sensing critic, $A_t^{d,i}$ preserves sample-specific evidence from the
trajectory following the sensing decision.

The final sensing advantage combines both:
\begin{equation}
A_t^{z,i}
=
\operatorname{Norm}
\left(
\alpha A_t^{c,i}
+
\beta A_t^{d,i}
\right),
\label{eq:sensing_policy_update}
\end{equation}
where $\operatorname{Norm}(\cdot)$ denotes advantage normalization, and
$\alpha$ and $\beta$ control the contributions of relative and realized
sensing credit, respectively. The sensing-policy ratio is
\begin{equation}
\eta_t^{i}
=
\frac{
\pi_{\theta_z}^{i}(z_t^{i} \mid e_t^{i})
}{
\pi_{\theta_{z,\mathrm{old}}}^{i}(z_t^{i} \mid e_t^{i})
},
\quad
\bar{\eta}_t^{i}
=
\operatorname{clip}(\eta_t^{i},1-\epsilon_z,1+\epsilon_z).
\end{equation}
The sensing policy is optimized using the clipped objective:
\begin{equation}
\mathcal{L}_{z}(\theta_z)
=
-
\mathbb{E}_{t,i}
\left[
\min
\left(
\eta_t^{i} A_t^{z,i},
\bar{\eta}_t^{i} A_t^{z,i}
\right)
\right]
+
\mathcal{R}_{z}.
\end{equation}
The regularization term $\mathcal{R}_{z}$ includes an entropy term that
encourages exploration over sensing modes and prevents premature
concentration on a single mode.

\section{Experiments}
\label{sec:experiments}
\begin{table*}[!t]
\centering
\caption{
Performance comparison across baselines.
Best results are shown in \textbf{bold}, and second-best results are
\underline{underlined}. Variant averages are weighted by the number of scenarios in each benchmark.
}
\label{tab:main_results}

\resizebox{\textwidth}{!}{
\begin{tabular}{@{}llccccccccc@{}}
\toprule
\multirow{2}{*}{Version}
& \multirow{2}{*}{Benchmark}
& \multicolumn{4}{c}{Fixed / Random}
& \multicolumn{4}{c}{MAPPO}
& \multirow{2}{*}{\shortstack{CASA\\(ours)}} \\
\cmidrule(lr){3-6}
\cmidrule(lr){7-10}
&
& Narrow
& Middle
& Wide
& Random
& 1-head
& 2-head
& SUGARL
& DSR
& \\
\midrule

\multirow{5}{*}{RDF}

& SMAX(s)
& 0.268\std{0.03}
& 0.521\std{0.08}
& \underline{0.596}\std{0.07}
& 0.284\std{0.05}
& 0.464\std{0.06}
& 0.579\std{0.02}
& 0.257\std{0.15}
& 0.582\std{0.12}
& \textbf{0.634}\std{0.03}
\\

& SMAX(h)
& 0.111\std{0.00}
& 0.488\std{0.05}
& \underline{0.491}\std{0.06}
& 0.230\std{0.01}
& 0.401\std{0.03}
& 0.443\std{0.05}
& 0.185\std{0.04}
& 0.340\std{0.03}
& \textbf{0.528}\std{0.05}
\\

& LBF
& 0.230\std{0.04}
& 0.017\std{0.01}
& 0.016\std{0.01}
& \underline{0.250}\std{0.05}
& 0.171\std{0.03}
& 0.186\std{0.03}
& 0.031\std{0.02}
& 0.031\std{0.01}
& \textbf{0.298}\std{0.04}
\\

& PP
& 0.432\std{0.08}
& 0.413\std{0.18}
& 0.232\std{0.10}
& 0.409\std{0.01}
& 0.396\std{0.13}
& 0.323\std{0.05}
& \underline{0.520}\std{0.05}
& 0.367\std{0.13}
& \textbf{0.568}\std{0.13}
\\

& \avgcell{Avg.}
& \avgcell{0.217}
& \avgcell{0.397}
& \avgcell{0.411}
& \avgcell{0.267}
& \avgcell{0.376}
& \avgcell{\underline{0.430}}
& \avgcell{0.205}
& \avgcell{0.366}
& \avgcell{\textbf{0.522}}
\\

\midrule

\multirow{5}{*}{Noisy}

& SMAX(s)
& 0.523\std{0.05}
& 0.625\std{0.09}
& 0.721\std{0.04}
& 0.639\std{0.09}
& \underline{0.742}\std{0.07}
& 0.661\std{0.10}
& 0.438\std{0.05}
& 0.723\std{0.06}
& \textbf{0.792}\std{0.04}
\\

& SMAX(h)
& 0.519\std{0.02}
& 0.667\std{0.06}
& \underline{0.690}\std{0.05}
& 0.602\std{0.02}
& 0.586\std{0.06}
& 0.636\std{0.02}
& 0.445\std{0.10}
& 0.659\std{0.03}
& \textbf{0.725}\std{0.03}
\\

& LBF
& 0.432\std{0.02}
& 0.029\std{0.01}
& 0.028\std{0.02}
& \underline{0.546}\std{0.06}
& 0.281\std{0.04}
& 0.480\std{0.03}
& 0.057\std{0.03}
& 0.025\std{0.02}
& \textbf{0.608}\std{0.04}
\\

& PP
& 0.704\std{0.06}
& 0.783\std{0.06}
& 0.720\std{0.10}
& \underline{0.882}\std{0.04}
& 0.873\std{0.05}
& 0.861\std{0.06}
& 0.866\std{0.08}
& 0.880\std{0.06}
& \textbf{0.906}\std{0.03}
\\

& \avgcell{Avg.}
& \avgcell{0.517}
& \avgcell{0.530}
& \avgcell{0.568}
& \avgcell{0.625}
& \avgcell{0.602}
& \avgcell{\underline{0.630}}
& \avgcell{0.395}
& \avgcell{0.569}
& \avgcell{\textbf{0.739}}
\\

\midrule

\overallcell{Overall}
& \overallcell{Avg.}
& \overallcell{0.367}
& \overallcell{0.464}
& \overallcell{0.489}
& \overallcell{0.446}
& \overallcell{0.489}
& \overallcell{\underline{0.530}}
& \overallcell{0.300}
& \overallcell{0.467}
& \overallcell{\textbf{0.630}}
\\

\bottomrule
\end{tabular}
}
\end{table*}

We address the following research questions:

\begin{center}
\fbox{
\begin{minipage}{0.94\columnwidth}
\begin{itemize}
\item \textbf{RQ1:} Does CASA improve task performance?
\item \textbf{RQ2:} Does CASA adapt sensing to task situations?
\item \textbf{RQ3:} Which CASA components affect performance?
\end{itemize}
\end{minipage}
}
\end{center}

\subsection{Experimental Setup}
\label{sec:exp_setup}

\begin{table}[!t]
\centering
\caption{Sensing variants used in the SCOPE environments.}\label{tab:sensing_variants}
\begin{adjustbox}{max width=\linewidth}
\begin{tabular}{@{}lll@{}}
\toprule
Version & Action space & Trade-off \\
\midrule
RDF
& Narrow / Middle / Wide
& Coverage $\uparrow$, visible detail $\downarrow$ \\

Noisy
& $z \in \{0,\ldots,6\}$
& Coverage $\uparrow$, noise $\uparrow$ \\
\bottomrule
\end{tabular}
\end{adjustbox}

\vspace{0.5em}
\footnotesize
\textit{Note.} For Noisy,
$
\tilde{o}^{(z)}=\mathbf{1}_{d\le R(z)}(o+\epsilon_z), \;
\epsilon_z\sim\mathcal{N}(0,\sigma^2(z)I), \;
\sigma(z)\propto R(z).
$
\end{table}

\subsubsection{Environments}
\label{sec:exp_environments}

We modify cooperative MARL environments from JaxMARL~\cite{rutherford2024jaxmarl} to instantiate the SCOPE formulation, allowing each agent to select both a task and sensing action at every timestep. We consider four task families: SMAX(s), SMAX(h), Level-Based Foraging (LBF), and cooperative predator--prey (PP). SMAX consists of combat scenarios in which allied agents coordinate to engage and defeat opposing units. SMAX(s) uses stationary opponents that attack enemies within range, emphasizing target search, whereas SMAX(h) uses heuristic rule-based opponents. LBF is a cooperative food-collection task in which agents coordinate to collect food items, while PP requires multiple predators to locate, pursue, and capture prey.

To model practical coverage--quality trade-offs, we consider two sensing variants, Range-Dependent Fidelity (RDF) and Noisy, as shown in Table~\ref{tab:sensing_variants}. In RDF, observation fidelity decreases with sensing range: narrow sensing provides detailed information, wide sensing provides broader but coarser observations, and the middle mode balances the two. In the Noisy variant, observation noise increases with sensing range, making narrow sensing accurate but spatially limited and wide sensing broader but less reliable.

\subsubsection{Baselines}
\label{sec:exp_baselines}

We compare CASA with several sensing baselines. \textbf{Fixed} and \textbf{Random} use predefined or uniformly sampled sensing ranges, respectively. \textbf{1-head} and \textbf{2-head} jointly learn task and sensing actions using a shared output head or separate heads. We further include \textbf{SUGARL}~\cite{activevisionRL}, adapted from single-agent active sensing to MARL, and \textbf{DSR}~\cite{liao2025dsr}, which selects a sensing range at the beginning of each episode and keeps it fixed during execution.

\subsubsection{Implementation Details}

We set $\alpha=0.7$ and $\beta=0.3$ in Eq.~\eqref{eq:sensing_policy_update}, and the delayed-return horizon to $H=16$ in Eq.~\eqref{eq:sensing_critic}.
The benchmark comparison reports mean $\pm$ standard deviation over five independent seeds. Appendices~\ref{app:environment_details}--\ref{app:baseline_details} provide the environment, training, and baseline specifications.

\subsection{Main Results}
\label{sec:main_results}

To address \textbf{RQ1}, we compare CASA against the baselines. As shown in Table~\ref{tab:main_results}, CASA achieves the best performance across all evaluated benchmarks and the highest average performance under both sensing variants. Appendix~\ref{sec:appendix_detailed_results} reports detailed learning curves.

Baseline effectiveness varies across environments, indicating that no single sensing strategy is consistently effective across tasks. The learned 1-head and 2-head baselines also show environment-dependent performance, whereas CASA consistently performs best. CASA further outperforms the multi-agent extension of SUGARL and DSR, supporting the benefit of adaptive sensing with sensing-specific credit assignment in cooperative tasks.

\subsection{Analysis of Adaptive Sensing}
\label{sec:exp_adaptivity}

To address \textbf{RQ2}, we examine how CASA adapts its sensing decisions across task situations, agent roles, and environments.

\subsubsection{Situation-Dependent Sensing}
\label{sec:exp_situation}
\begin{table*}[!t]
\centering
\caption{Phase and context partitions used for situation-dependent sensing analysis.}
\label{tab:context_analysis}
\footnotesize

\begin{tabularx}{\linewidth}{@{}>{\raggedright\arraybackslash}p{0.16\linewidth}>{\raggedright\arraybackslash}p{0.30\linewidth}>{\raggedright\arraybackslash}X@{}}
\toprule
Partition & Bins / Conditions ($c$) & Definition \\
\midrule

Episode Phase (EP)
& Early, Middle, Late
& Temporal phase determined solely by normalized episode progress
$t/T_{\max}$. \\[2pt]

Semantic Phase (SP)
& Search, Approach, Execution, Reposition
& Task-specific phase based on reference target visibility, distance,
action availability, and recovery status, with benchmark-specific semantics. \\[2pt]

Distance (D)
& Near, Mid, Far, No valid target
& Distance to the nearest valid target using benchmark-specific thresholds. \\[2pt]

Action Availability (AA)
& Available, Unavailable
& Whether a task-relevant action, such as attack, load, or capture, is feasible. \\[2pt]

Uncertainty (U)
& Certain, Uncertain
& Whether the valid target is outside the reference sensing range or
ambiguous under the reference configuration. \\

\bottomrule
\end{tabularx}

\vspace{3pt}
\scriptsize
\textit{Note:}
Sensing-dependent context variables are computed using a fixed reference
mode $z^{\mathrm{ref}}$ (the default middle sensing configuration), independent
of the policy-selected $z_t$.
For SP, task semantics are benchmark-specific: SMAX uses search, approach,
and engagement/focus-fire; LBF uses exploration/re-search, approach, and
coordination-load; PP uses search, chase, capture, and reposition.
Distance thresholds are benchmark-specific.
Uncertainty includes $d_t > r(z^{\mathrm{ref}})$ and target ambiguity under
the reference sensing configuration.
\end{table*}

To examine whether CASA adapts sensing to different task situations, we partition each timestep according to the phase and context variables summarized in Table~\ref{tab:context_analysis}.
To avoid defining these contexts using the sensing decision being analyzed, sensing-dependent context variables are computed using a fixed reference sensing mode $z^{\mathrm{ref}}$, set to the environment-default middle sensing configuration.
Thus, target visibility, uncertainty, and the semantic phases derived from them are defined independently of the sensing mode $z_t$ selected by the evaluated policy.

For a context variable $C$ and bin $c\in\mathcal{C}$, we define the conditional sensing distribution as
$p_c(z)=P(Z_t=z\mid C_t=c)$ and compare these distributions across context bins.

We quantify this dependence using Jensen--Shannon (JS) divergence and normalized mutual information (NMI). Let $K=|\mathcal{C}|$ and $m_{cc'}=(p_c+p_{c'})/2$. The pairwise divergence is
\begin{equation}
\mathrm{JS}(p_c,p_{c'})
=
\frac{1}{2}D_{\mathrm{KL}}(p_c\Vert m_{cc'})
+
\frac{1}{2}D_{\mathrm{KL}}(p_{c'}\Vert m_{cc'}),
\end{equation}
and we average it over all pairs of context bins:
\begin{equation}
\mathrm{JS}(C,Z)
=
\frac{2}{K(K-1)}
\sum_{c<c'}
\mathrm{JS}(p_c,p_{c'}).
\end{equation}
Higher JS ($\uparrow$) indicates greater variation in sensing distributions across situations. We additionally measure statistical dependence using
\begin{equation}
\mathrm{NMI}(C,Z)
=
\frac{2I(C;Z)}{H(C)+H(Z)},
\end{equation}
where $I(C;Z)$ is mutual information and $H(\cdot)$ is entropy. Higher NMI ($\uparrow$) indicates a stronger association between task situation and sensing decision.

\begin{figure}[!t]
    \centering
    \includegraphics[width=0.9\linewidth]{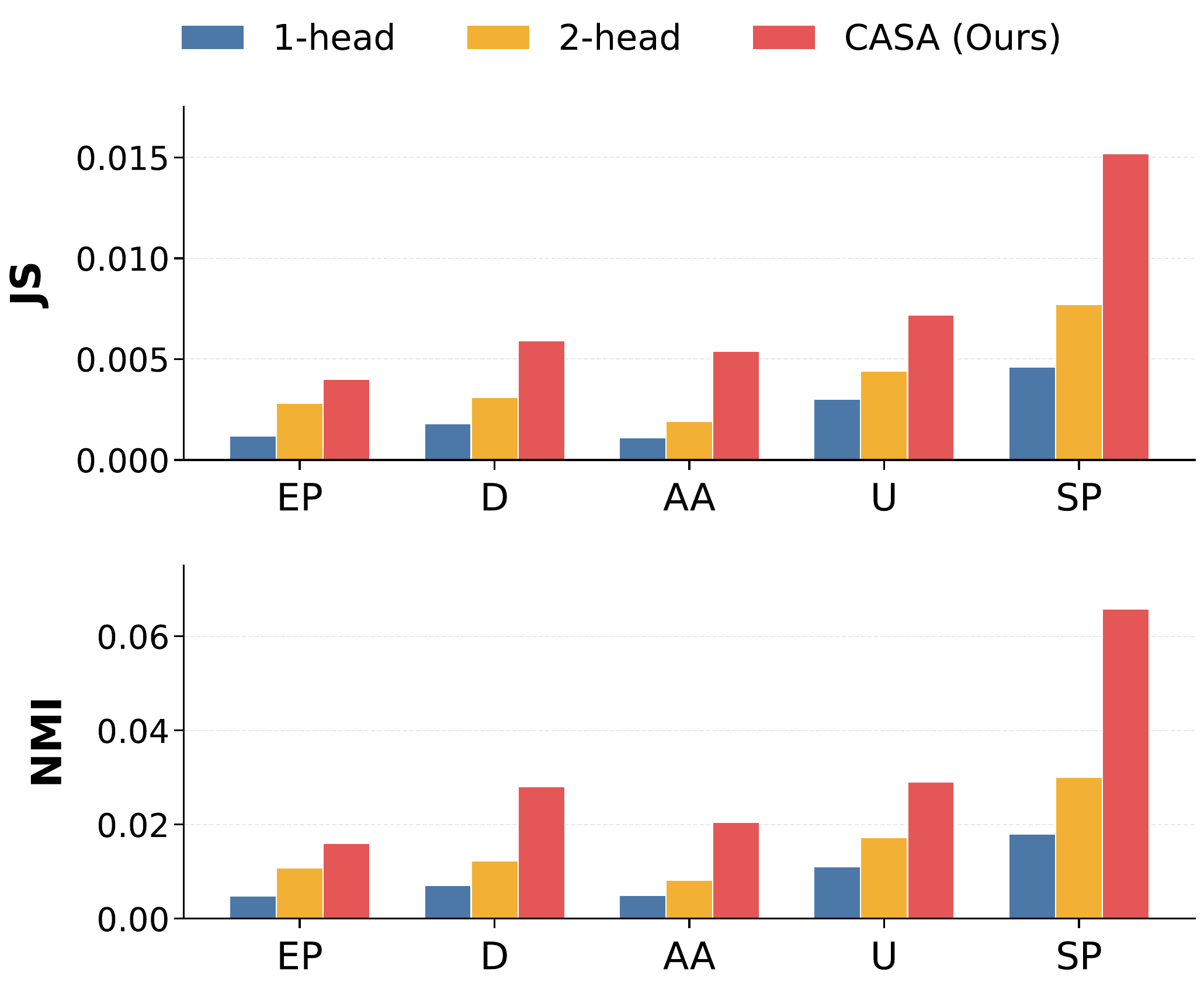}
    \caption{JS divergence and NMI between sensing actions and the phase and context partitions defined in Table~\ref{tab:context_analysis}.}
    \label{fig:phase_sensitivity}
\end{figure}

As shown in Fig.~\ref{fig:phase_sensitivity}, CASA achieves higher JS ($\uparrow$) and NMI ($\uparrow$) than the 1-head and 2-head baselines across all evaluated context variables. CASA therefore changes its sensing behavior more distinctly according to episode progress, target distance, action availability, uncertainty, and semantic task stage.
Because these context labels are defined independently of the selected sensing mode, the larger differences for semantic phase and uncertainty indicate that CASA adapts its sensing decisions to task-relevant situations rather than merely reflecting differences induced by its own sensing choices.

\begin{table}[!t]
\centering
\caption{Agent- and role-level sensing specialization by NMI.
\textbf{Bold} and \underline{underlined} values indicate best and second-best results.}
\label{tab:agent_role_nmi}
\resizebox{\linewidth}{!}{
\begin{tabular}{@{}llccc|ccc@{}}
\toprule
\multirow{2}{*}{Version} & \multirow{2}{*}{Benchmark}
& \multicolumn{3}{c|}{AgentNMI}
& \multicolumn{3}{c}{RoleNMI} \\
\cmidrule(lr){3-5}
\cmidrule(lr){6-8}
&
& 1-head & 2-head & \cellcolor{gray!12}CASA
& 1-head & 2-head & \cellcolor{gray!12}CASA \\
\midrule
\multirow{4}{*}{RDF}
& SMAX(s)
& 0.046 & \underline{0.051} & \cellcolor{gray!12}\textbf{0.054}
& \underline{0.038} & 0.020 & \cellcolor{gray!12}\textbf{0.109} \\

& SMAX(h)
& 0.032 & \textbf{0.062} & \cellcolor{gray!12}\underline{0.043}
& 0.011 & \underline{0.090} & \cellcolor{gray!12}\textbf{0.098} \\

& LBF
& 0.004 & \underline{0.005} & \cellcolor{gray!12}\textbf{0.047}
& \underline{0.027} & 0.010 & \cellcolor{gray!12}\textbf{0.122} \\

& PP
& \underline{0.091} & 0.061 & \cellcolor{gray!12}\textbf{0.361}
& 0.003 & \underline{0.008} & \cellcolor{gray!12}\textbf{0.038} \\

\midrule
\multirow{4}{*}{Noisy}
& SMAX(s)
& \underline{0.035} & 0.031 & \cellcolor{gray!12}\textbf{0.036}
& 0.048 & \textbf{0.077} & \cellcolor{gray!12}\underline{0.064} \\

& SMAX(h)
& 0.016 & \underline{0.020} & \cellcolor{gray!12}\textbf{0.067}
& 0.002 & \underline{0.028} & \cellcolor{gray!12}\textbf{0.182} \\

& LBF
& 0.005 & \underline{0.011} & \cellcolor{gray!12}\textbf{0.037}
& 0.002 & \underline{0.007} & \cellcolor{gray!12}\textbf{0.018} \\

& PP
& 0.088 & \textbf{0.195} & \cellcolor{gray!12}\underline{0.100}
& \textbf{0.020} & \underline{0.007} & \cellcolor{gray!12}0.007 \\

\bottomrule
\end{tabular}
}
\end{table}

Appendix~\ref{app:situation_results} reports the full results by benchmark and sensing variant.

\subsubsection{Sensing Specialization Across Agents and Roles}
\label{sec:exp_agent}

We examine whether sensing behavior differs across agent identities and task roles. Agent-level specialization is measured by the association between agent identity and sensing mode. For role-level analysis, we infer task roles post hoc by clustering behavioral and contextual features from evaluation rollouts.

For each agent instance, defined as an agent within a scenario and evaluation run, we construct the feature vector
\begin{equation}
\mathbf{x}_i=
[
\bar{d}_i,
\rho_i^{\mathrm{vis}},
\rho_i^{\mathrm{avail}},
\rho_i^{\mathrm{act}},
\rho_i^{\mathrm{unc}}
],
\end{equation}
where $\bar{d}_i$ is the mean distance to the nearest target, and the remaining terms denote target visibility, action availability, target-related action, and uncertainty rates, respectively.
As in the situation-dependent analysis, target visibility and uncertainty are computed using the fixed reference sensing mode $z^{\mathrm{ref}}$, rather than the sensing mode selected by the evaluated policy.
We cluster these features into three groups, interpreted as search/scout, approach/support, and engagement/executor roles. These roles are used only for the analysis and are not provided during training. Using the NMI defined in Section~\ref{sec:exp_situation}, we measure agent- and role-level specialization as
\begin{equation}
\mathrm{AgentNMI}=\mathrm{NMI}(\mathrm{ID},Z),
\ \
\mathrm{RoleNMI}=\mathrm{NMI}(\mathrm{Role},Z),
\end{equation}
where $\mathrm{ID}$, $\mathrm{Role}$, and $Z$ denote agent identity, inferred role, and sensing mode, respectively. AgentNMI captures differences across individual agents, whereas RoleNMI measures the association between sensing choices and inferred roles.

As shown in Table~\ref{tab:agent_role_nmi}, CASA achieves the highest AgentNMI in six of eight settings and the highest RoleNMI in six settings. The generally higher RoleNMI suggests that CASA's sensing differences are associated with task-related behavioral roles rather than only agent identity.

Appendix~\ref{app:role_analysis} details the role inference procedure and Appendix~\ref{app:role_results} gives the full specialization results.

\begin{figure}[t]
    \centering
    \includegraphics[width=0.95\linewidth]{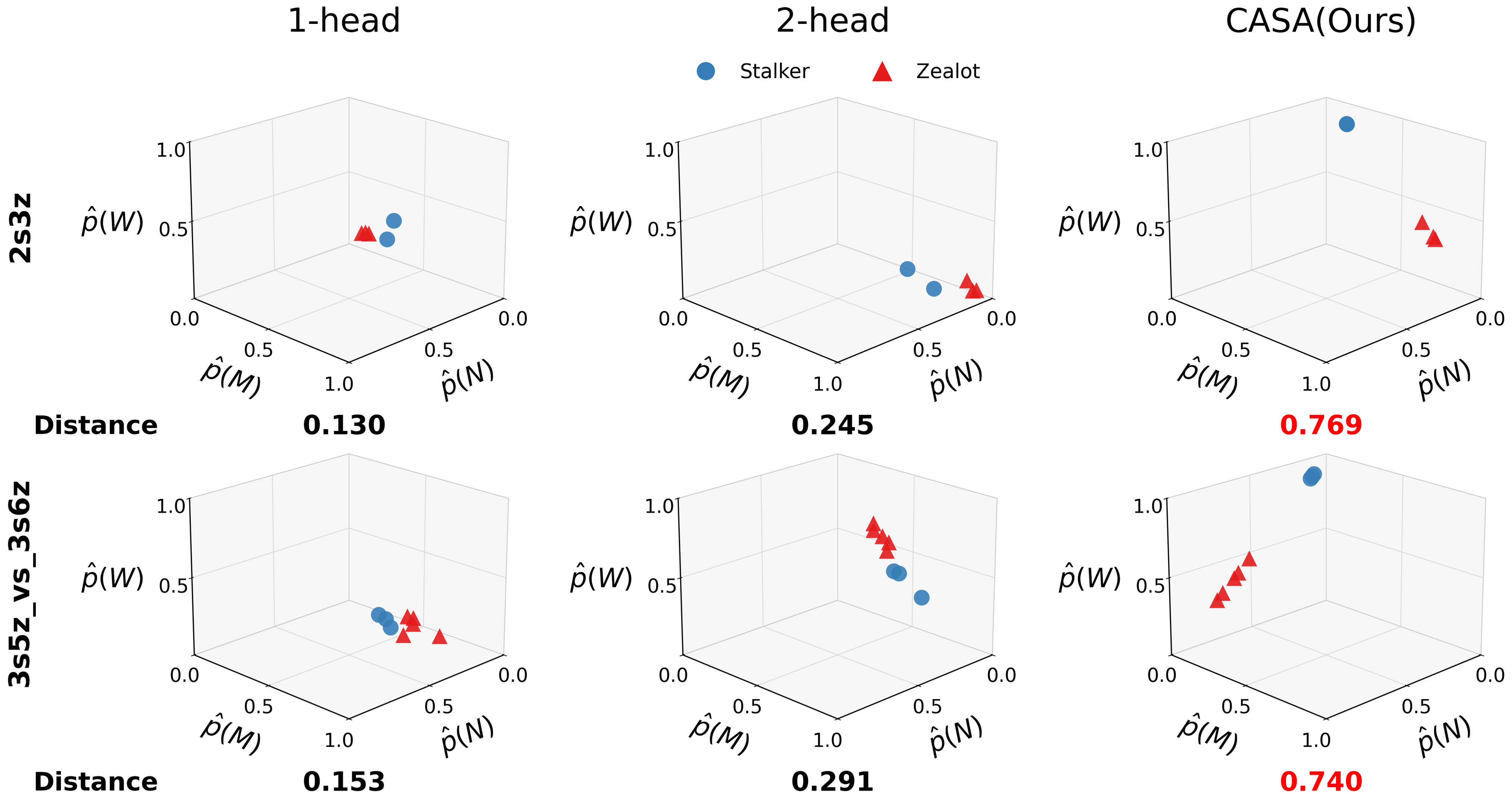}
    \caption{Sensing specialization across heterogeneous unit types in Noisy SMAX(h). Each point represents an agent's distribution over narrow, middle, and wide sensing, with markers indicating Stalker and Zealot units. The value below each panel denotes the mean pairwise distance between distributions.}
    \label{fig:exp_stalker_zealot}
\end{figure}

We further analyze sensing across agent types in Noisy SMAX(h) scenarios with heterogeneous Stalker and Zealot units. Figure~\ref{fig:exp_stalker_zealot} shows each agent's empirical distribution over narrow, middle, and wide modes. CASA produces the largest average distance between the sensing distributions of the two unit types in both scenarios, while the 1-head and 2-head baselines show more similar distributions. This suggests that CASA learns distinct sensing behaviors for agents with different task capabilities.

Overall, although CASA is not trained with explicit role labels or a type-specialization objective, its sensing behavior exhibits systematic specialization across agent identities, inferred behavioral roles, and heterogeneous agent types.

\subsection{Transferability of the Sensing Policy}
\label{sec:exp_transfer}
\begin{figure}[!t]
    \centering
    \includegraphics[width=0.9\linewidth]{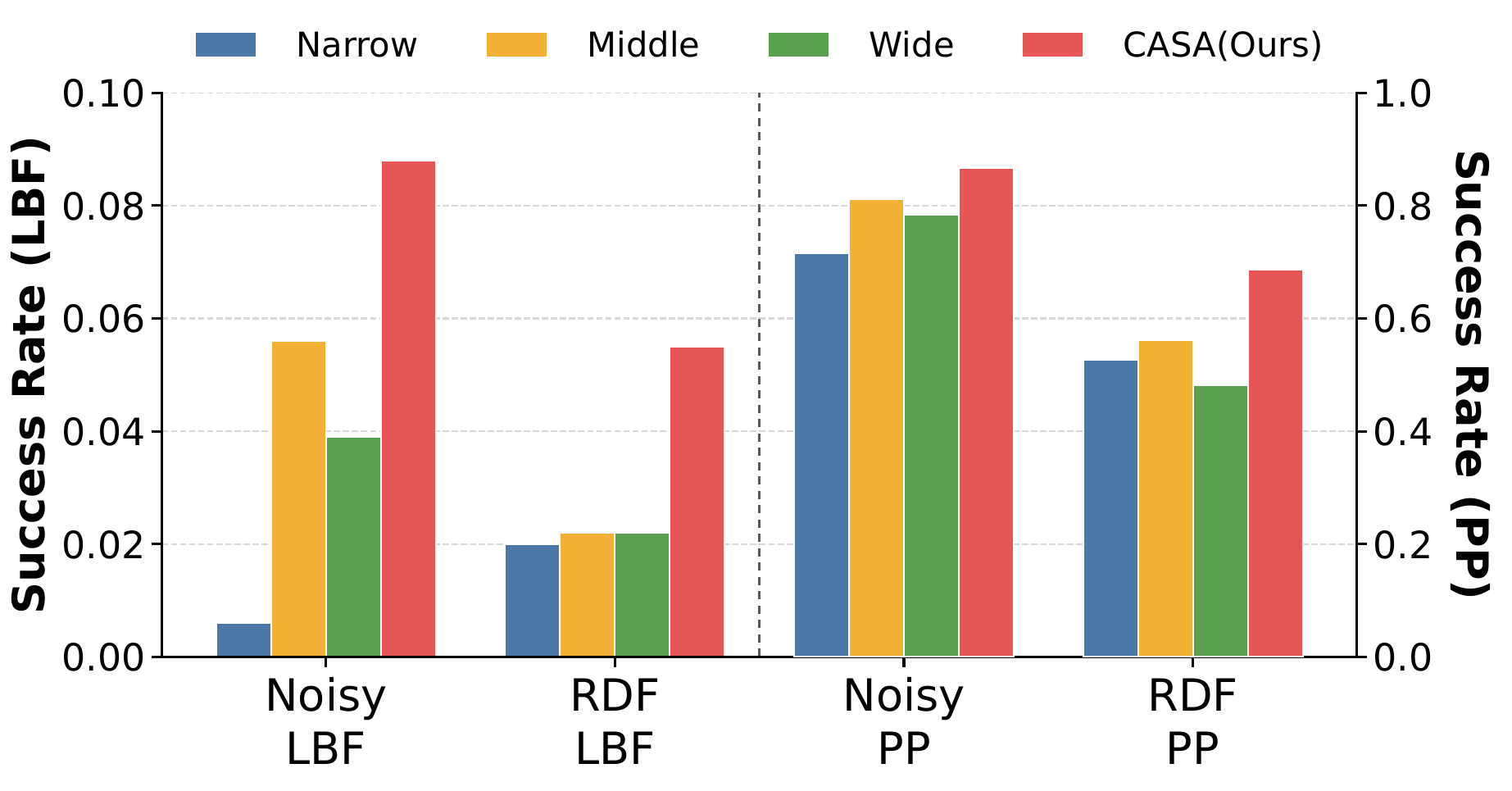}
    \caption{Performance of fixed sensing strategies and the transferred CASA sensing policy when paired with an independently trained action policy.}
    \label{fig:random_action}
    \end{figure}

We assess whether the sensing policy learned by CASA remains effective when paired with a different action policy. Specifically, we combine the CASA sensing policy with an independently trained action policy whose observations were generated using uniformly random sensing during training. At evaluation, we keep the action policy fixed and compare fixed narrow, middle, and wide sensing with the CASA sensing policy. This setup isolates the learned sensing policy from its original action policy.

As shown in Fig.~\ref{fig:random_action}, the transferred CASA sensing policy outperforms every fixed sensing mode in LBF and PP under both RDF and Noisy variants. The learned sensing policy thus remains useful with an independently trained action policy. Appendix~\ref{app:transfer_details} reports the full comparison, including uniformly random sensing, which achieves higher success rates than transferred CASA in these four settings.

\subsection{Evaluation without Explicit Sensing Trade-offs}
\label{sec:exp_original}

We further evaluate CASA in SMAX and LBF without the explicit sensing trade-offs used in the RDF and Noisy variants. Sensing actions are retained, but increasing the sensing range introduces neither fidelity degradation nor observation noise. This experiment examines whether CASA remains effective when sensing range is not coupled with observation quality.

\begin{figure}[!t]
    \centering
    \includegraphics[width=0.95\linewidth]{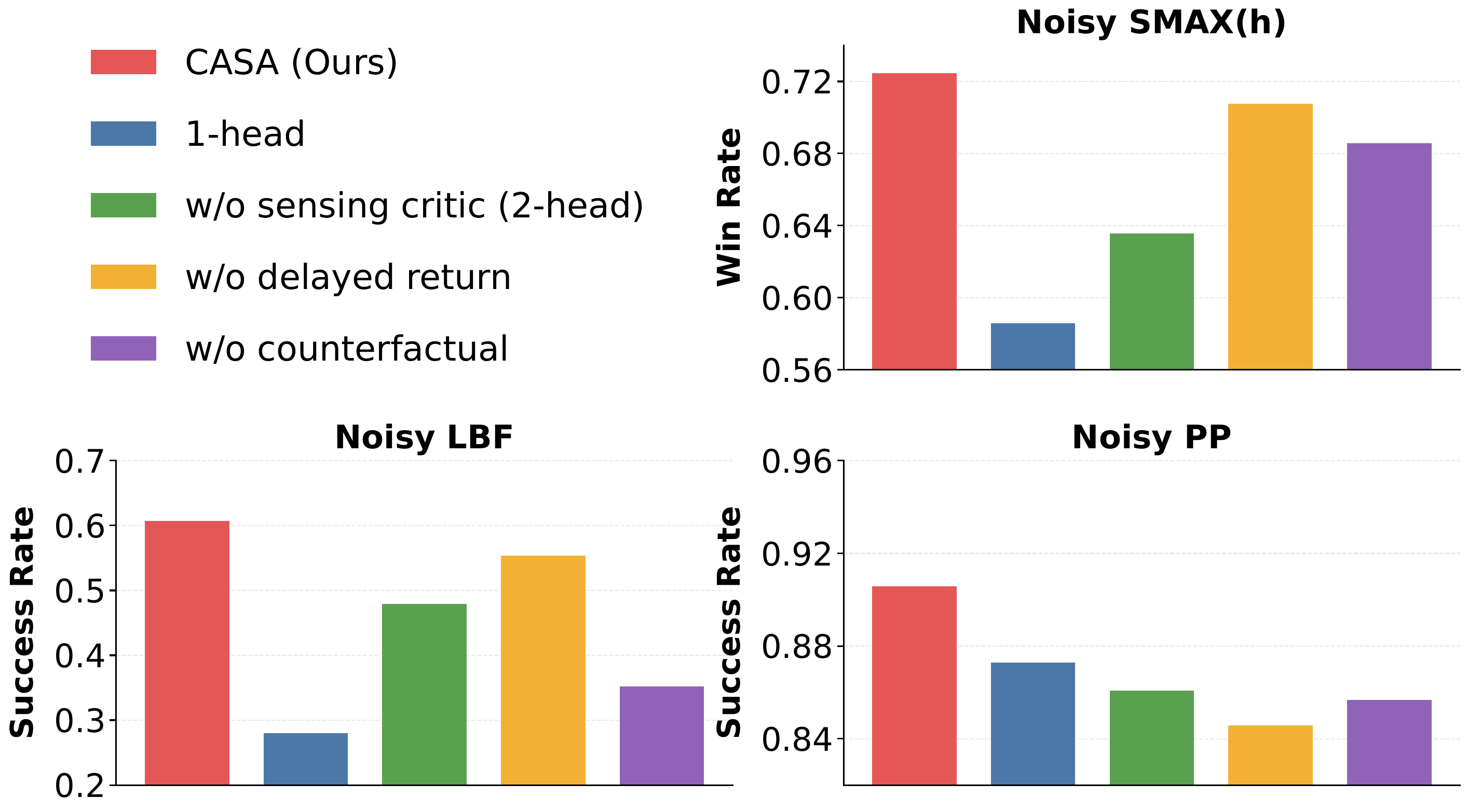}
    \caption{Ablation results obtained by removing the sensing critic, delayed return, or counterfactual sensing advantage from CASA.}
    \label{fig:ab1_wo_component}
    \end{figure}

\begin{figure}[!t]
    \centering
    \includegraphics[width=0.95\linewidth]{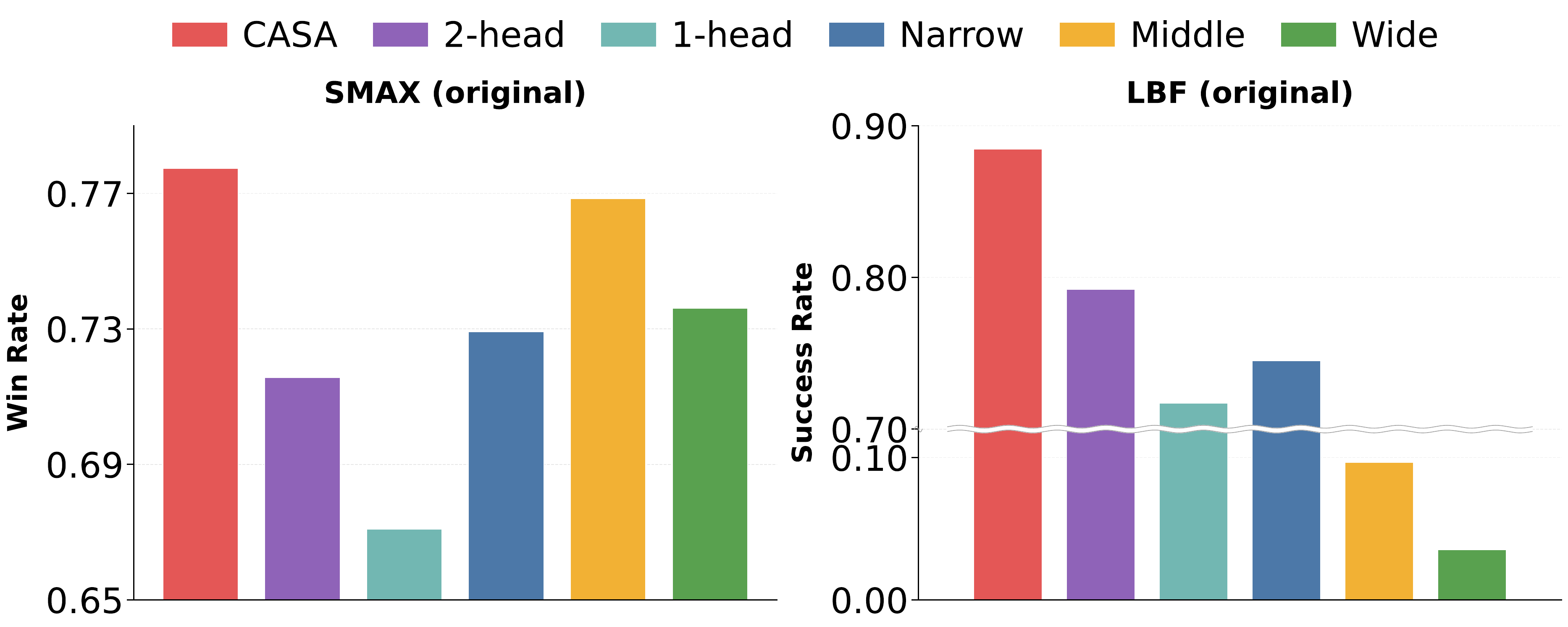}
    \caption{Performance in the original SMAX and LBF environments without explicit coverage--fidelity trade-offs.}
    \label{fig:ab2_original}
\end{figure}

As shown in Fig.~\ref{fig:ab2_original}, CASA achieves the highest performance in both SMAX and LBF. In SMAX, CASA obtains the highest win rate, slightly outperforming the best fixed strategy while also surpassing the 1-head and 2-head baselines. In LBF, CASA achieves a substantially higher success rate than all baselines, including learned and fixed sensing strategies. These results indicate that sensing-specific credit assignment remains beneficial even when sensing modes do not explicitly trade observation coverage for fidelity.

\subsection{Ablation Study}
\label{sec:exp_ablation}

We assess CASA's main components by removing the sensing critic, delayed return, and counterfactual sensing advantage. The 1-head policy is included as a reference. In \textit{w/o sensing critic}, the sensing-specific critic is removed and the sensing branch uses a standard actor--critic update, as in the 2-head baseline. The remaining variants modify Eq.~\ref{eq:sensing_policy_update}: \textit{w/o delayed return} removes $A_t^{d,i}$, while \textit{w/o counterfactual} removes $A_t^{c,i}$.

As shown in Fig.~\ref{fig:ab1_wo_component}, the complete CASA model performs best across all three benchmarks. Component importance varies by environment: removing the counterfactual advantage causes the largest degradation in LBF, while removing the sensing critic causes the largest drop in SMAX(h). In PP, all ablated variants underperform the complete model. These results indicate complementary benefits of the three components, with task-dependent contributions.

\subsection{Case Study}
\label{sec:exp_case}

To assess CASA in practice, we study its sensing behavior in a multi-robot predator--prey task with three predators and one prey. Policies are trained in JaxRobotarium~\cite{jain2025jaxrobotarium} and evaluated on physical robots in Robotarium~\cite{wilson2020robotarium}.

\begin{figure*}[!t]
    \centering
    \includegraphics[width=0.88\linewidth]{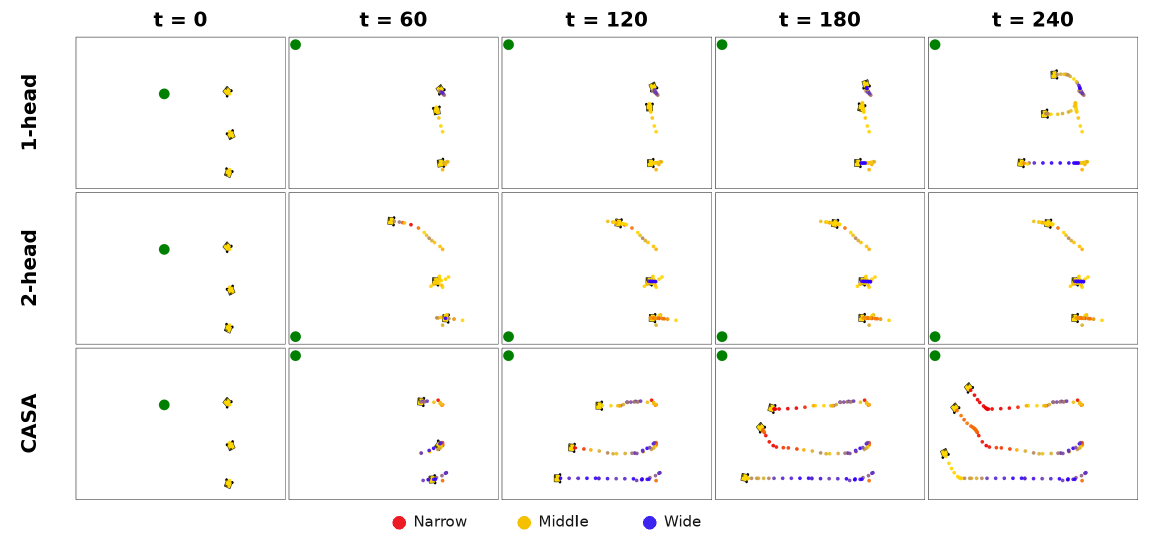}
\caption{Simulation case study in the JaxRobotarium predator--prey task. Rows show trajectories of 1-head, 2-head, and CASA over time, with colors denoting sensing modes. While 1-head and 2-head fail to locate the prey, CASA uses wide sensing during search and narrows its range as agents approach.}
\label{fig:case_study_robot}
\end{figure*}

Figure~\ref{fig:case_study_robot} compares trajectories and sensing decisions of the 1-head, 2-head, and CASA policies. The 1-head and 2-head agents often select narrow or middle sensing even when the prey is far away, resulting in unreliable detection and task failure. CASA instead uses wide sensing to locate the prey around $t=60$ and progressively narrows its range as agents approach the target at $t=180$ and $t=240$. The farthest agent maintains wide sensing longer, showing that CASA adapts sensing to each agent's relative position and task situation.

\begin{figure*}[!ht]
    \centering
    \includegraphics[width=0.87\linewidth]{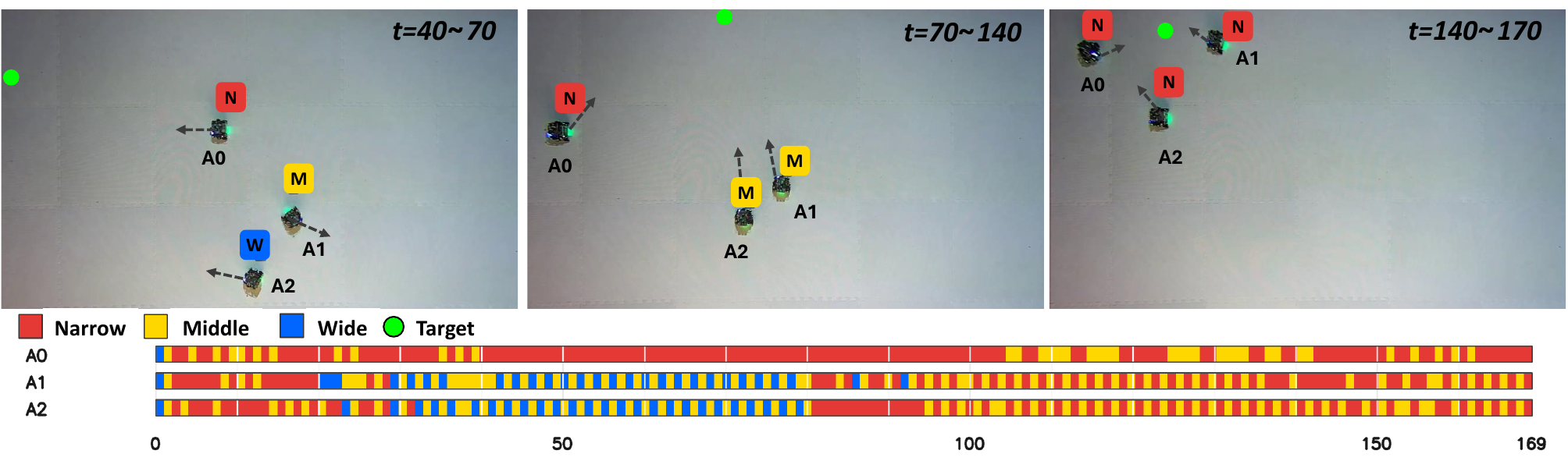}
\caption{Real-robot deployment of CASA in Robotarium. \textbf{(Top)}: snapshots of the predator--prey task over three time intervals. \textbf{(Bottom)}: sensing-mode sequences for agents A0--A2. Agents use wider sensing while searching and shift toward narrow sensing after locating and approaching the target.}

    \label{fig:real_robot}
\end{figure*}

We further deploy the learned policy on physical robots, as shown in Fig.~\ref{fig:real_robot}. Agent \texttt{A0} remains close to the target and mainly selects narrow sensing, whereas \texttt{A1} and \texttt{A2} initially use middle or wide sensing when the target is not visible around $t=40$--$70$. After locating and approaching the target, both increasingly switch to narrow sensing. These results demonstrate sim-to-real transfer of CASA's situation-dependent sensing policy. Appendix~\ref{app:robotarium_details} describes the training and deployment settings.

Appendices~\ref{app:information_gain_task_performance} and~\ref{app:task_performance_sensing_costs} report additional experiments on information-gain-based sensing and task performance under sensing costs.

\section{Limitations}
\label{sec:limitations}

Our evaluation uses simplified sensing models and environments that
do not fully capture real-world conditions. Although the case study provides
physical validation, evaluation in more realistic and dynamic environments
remains necessary. We also consider only predefined discrete sensing modes.
Future work will extend CASA to continuous sensing control and inter-agent
communication.

\section{Conclusion}
\label{sec:conclusion}

We introduced SCOPE, a cooperative multi-agent active sensing formulation in
which each agent selects both a task action and a sensing action. Unlike
standard MARL with environment-defined observations, SCOPE models sensing as a
decision that determines subsequent observations, creating a credit-assignment
challenge because its effect on task performance is delayed and indirect.

To address this challenge, we proposed CASA, which separates task-action and
sensing-action learning and assigns sensing-specific credit using a sensing
critic, counterfactual sensing advantage, and delayed return. Across
SCOPE-formulated MARL benchmarks, CASA outperforms fixed, random, and learned
sensing baselines while adapting to task situations and agent roles. The learned
sensing policy also remains effective with an independently trained action
policy, and Robotarium experiments demonstrate sim-to-real transfer. Overall,
the results show that jointly learning what to observe and how to act is
effective for cooperative decision-making under controllable partial
observability.

\ifsubmission
\else
\section*{ACKNOWLEDGMENT}
An AI-based image generation tool was used to assist in creating the illustration in Fig. 1 and Fig. 2. The authors reviewed and finalized the figure and take full responsibility for its content.
\fi

\bibliographystyle{IEEEtran}
\bibliography{references}

\onecolumn
\appendices

\section{Detailed Environment Specifications}
\label{app:environment_details}

We evaluate adaptive sensing in four cooperative multi-agent task families:
SMAX(s), SMAX(h), Level-Based Foraging (LBF), and cooperative
predator--prey (PP). In SMAX(s), the opponent follows a
\texttt{stationary\_shooter} policy in JaxMARL\cite{rutherford2024jaxmarl} that remains stationary and attacks
enemies within its attack range, emphasizing target search and discovery.
In SMAX(h), the opponent instead follows a heuristic policy that actively
behaves according to predefined rules.  Each task is instantiated with either a Range-Dependent Fidelity (RDF) or Noisy sensing variant.  A sensing action $z_t^i$ affects only agent $i$'s observation at the next decision point,
\begin{equation}
o_{t+1}^i=O^i(s_{t+1};z_t^i),
\end{equation}
and never changes the transition, task reward, action-availability rule, loading rule, or capture rule.  Thus any performance difference is attributable to information acquisition rather than a hidden task-action gate.  Sensing costs are zero in the experiments reported in the main paper.

\subsection{Sensing semantics}

For RDF sensing, the three modes are Narrow (N), Middle (M), and Wide (W).  Increasing range decreases detail: N preserves the richest local features, M retains intermediate detail, and W supplies the largest field of view with coarsened position information.  For Noisy sensing, the observation range and additive Gaussian noise both increase with the sensing level.  The noisy environments use seven ordered levels in the released implementation; for plots and analyses they are grouped into narrow, middle, and wide thirds.

\begin{table}[!htbp]
\centering
\caption{Default sensing parameters used by the released environments.  SMAX ranges multiply each unit type's native sight range.  LBF ranges are grid-cell radii, and PP ranges are continuous-space radii.}
\label{tab:env_sensor_parameters}
\small
\begin{tabular}{lcccc}
\toprule
Task & N & M & W & Noisy setting \\
\midrule
SMAX & $0.5\times$ & $1.0\times$ & $1.75\times$ & level-proportional noise \\
LBF  & 1 & 2 & 4 & $\sigma_{\mathrm{ref}}=0.08$, clipped at 0.35 \\
PP   & 0.75 & 1.50 & 3.00 & $\sigma_{\mathrm{ref}}=0.05$, clipped at 0.25 \\
\bottomrule
\end{tabular}
\end{table}

The exact seven-level range--noise schedules are listed in Table~\ref{tab:noisy_sensor_parameters}.  In each environment, the reference noise is specified at the middle level $z=3$ and scales linearly with range, subject to the implementation's upper clip.

\begin{table}[!htbp]
\centering
\caption{Seven-level range $R(z)$ and Gaussian noise standard deviation $\sigma(z)$ for the noisy environments.  SMAX ranges are native-sight multipliers.}
\label{tab:noisy_sensor_parameters}
\small
\setlength{\tabcolsep}{3.5pt}
\begin{tabular}{lc*{7}{c}}
\toprule
Task & Quantity & $z{=}0$ & $z{=}1$ & $z{=}2$ & $z{=}3$ & $z{=}4$ & $z{=}5$ & $z{=}6$ \\
\midrule
SMAX & $R$ & .5000 & .7083 & .9167 & 1.1250 & 1.3333 & 1.5417 & 1.7500 \\
     & $\sigma$ & .0800 & .1133 & .1467 & .1800 & .2133 & .2467 & .2500 \\
LBF  & $R$ & 1 & 2 & 3 & 4 & 5 & 6 & 7 \\
     & $\sigma$ & .0200 & .0400 & .0600 & .0800 & .1000 & .1200 & .1400 \\
PP   & $R$ & .6000 & .8333 & 1.0667 & 1.3000 & 1.5333 & 1.7667 & 2.0000 \\
     & $\sigma$ & .0231 & .0321 & .0410 & .0500 & .0590 & .0679 & .0769 \\
\bottomrule
\end{tabular}
\end{table}

In SMAX, a local observation contains visible units' relative position, health, unit type, and action availability, together with the agent's sensing information; the centralized state retains the underlying global unit state and sensing modes.  The task action space is the standard SMAX no-op/stop/move/attack-target space.  The RDF wide mode coarsens relative position, the middle mode retains intermediate attributes, and the narrow mode exposes the richest local features within its smaller radius.

In LBF, observations encode relative food and agent locations and levels, along with sensing-mode features.  Task actions are stay, north, south, west, east, and load; the centralized state contains the full grid configuration, agent/food levels, loading state, and sensing modes.  The main suite varies the number of agents and foods over $(3,3)$, $(4,4)$, $(4,5)$, and $(5,5)$ on $8\times8$ and $12\times12$ grids.  Loading is determined only by task state and the task action.

In PP, local observations contain relative ego, teammate, prey, and landmark kinematics when visible, plus sensing-mode features; the centralized state retains the complete positions, velocities, caught flags, and modes.  The six task actions are no-op, four cardinal movements, and catch.  The 3-, 6-, and 9-agent tasks contain one, two, and three prey, respectively, with two landmarks per prey.  The capture radius is 1.5 and a successful capture yields reward 10.  Capture is independent of the selected sensor.

The RDF/noisy episode limits are 170/200 for SMAX(s) and SMAX(h), 100/100 for LBF, and 100/50 for PP.  These limits are part of the named benchmark variants rather than tuned per method.

\subsection{Scenario suites and metrics}

SMAX(s) and SMAX(h) each contain 14 scenarios: \texttt{3m}, \texttt{2s3z}, \texttt{3s5z}, \texttt{5m\_vs\_6m}, \texttt{8m}, \texttt{10m\_vs\_11m}, \texttt{27m\_vs\_30m}, \texttt{3s\_vs\_5z}, \texttt{3s5z\_vs\_3s6z}, \texttt{6h\_vs\_8z}, \texttt{25m}, and the 5-, 10-, and 20-unit SMACv2 compositions.  LBF contains the eight agent/food/grid combinations described above.  PP contains the 3-, 6-, and 9-predator cases.  We report win rate for SMAX and success rate for LBF/PP.

\section{Detailed Implementation Details}
\label{app:implementation_details}

All methods use recurrent MAPPO~\cite{mappo} and centralized training with decentralized execution.  An agent observation is embedded by a fully connected layer, passed through a GRU, and transformed by a second fully connected layer.  The task and sensing distributions are then produced from the same recurrent representation.  The centralized value function uses the global state during training only.  The sensing critic is a separate recurrent network that receives the local observation history and outputs one value for every sensing mode.  Unless stated otherwise, hidden layers and GRU states have width 128, use ReLU activations, and are initialized orthogonally.

\begin{table}[!htbp]
\centering
\caption{Shared MAPPO optimization settings.}
\label{tab:mappo_hyperparameters}
\small
\begin{tabular}{lc}
\toprule
Hyperparameter & Value \\
\midrule
Discount $\gamma$ / GAE $\lambda$ & 0.99 / 0.95 \\
Task/sensing PPO clip $\epsilon,\epsilon_z$ & 0.2 / 0.2 \\
Update epochs / minibatches & 4 / 4 \\
Rollout length & 128 \\
Learning rate & $2\times10^{-3}$, linearly annealed \\
Optimizer & Adam, $\epsilon_{\mathrm{Adam}}=10^{-5}$ \\
Value-loss coefficient & 0.5 \\
Actor/critic hidden size & 128 \\
CASA delayed-return horizon $H$ & 16 \\
Counterfactual coefficient $\alpha$ & 0.7 \\
Delayed-return coefficient $\beta$ & 0.3 \\
Number of training seeds & 5 \\
\bottomrule
\end{tabular}
\end{table}

SMAX uses 128 parallel environments, entropy coefficient 0, and maximum gradient norm 0.25.  The PP configuration uses 16 environments, entropy coefficient 0.01, and maximum gradient norm 0.5.  The LBF runner uses the same recurrent MAPPO implementation and task-specific environment batch settings.

\section{CASA Training Algorithm}
\label{app:casa_algorithm}

Algorithm~\ref{alg:casa} gives the complete training procedure.  CASA augments recurrent MAPPO with a factorized sensing actor and a sensing critic $Q_z(h,z)$.
The counterfactual baseline averages the estimated utility of the sensing modes under a uniform reference distribution, independently of the current sensing policy.

\begin{algorithm}[!htbp]
\caption{Counterfactual Adaptive Sensing Assignment (CASA)}
\label{alg:casa}
\small
\begin{algorithmic}[1]

\Require task actor $\pi_{\theta_a}$, sensing actor $\pi_{\theta_z}$,
value critic $V_\phi$, sensing critic $Q_\psi^z$,
horizon $H$, coefficients $\alpha,\beta$

\For{each MAPPO iteration}

    \State reset recurrent states and obtain $o_0,s_0$

    \For{$t=0,\ldots,T-1$}

        \For{each agent $i$}
            \State compute history representation
            $e_t^i \leftarrow f_\omega(h_t^i)$
            \State sample
            $a_t^i \sim \pi_{\theta_a}^i(\cdot \mid e_t^i)$
            and
            $z_t^i \sim \pi_{\theta_z}^i(\cdot \mid e_t^i)$
        \EndFor

        \State execute joint task action $\mathbf{a}_t$ and receive
        $r_t,s_{t+1}$
        \State construct
        $o_{t+1}^i=\mathcal{O}^i(s_{t+1};z_t^i)$
        for each agent $i$
        \State store rollout transitions

    \EndFor

    \State compute task advantages $A_t^a$ and targets for $V_\phi$

    \State compute sensing targets
    $G_t^i \leftarrow
    \sum_{k=1}^{H}\gamma^{k-1}r_{t+k}$

    \For{each PPO epoch and recurrent minibatch}

        \State update $V_\phi$ using the task value loss

        \State update $Q_\psi^z$ using
        $\left(Q_\psi^z(e_t^i,z_t^i)-G_t^i\right)^2$

        \State $b_t^i \leftarrow
        \frac{1}{|\mathcal{Z}^i|}
        \sum_{z'\in\mathcal{Z}^i}
        Q_\psi^z(e_t^i,z')$
        \Comment{Eq.~\ref{eq14}}

        \State $A_t^{c,i} \leftarrow
        Q_\psi^z(e_t^i,z_t^i)-b_t^i$

        \State $A_t^{d,i} \leftarrow
        G_t^i-\overline{G}$

        \State $A_t^{z,i} \leftarrow
        \operatorname{Norm}
        \left(
        \alpha A_t^{c,i}
        +
        \beta A_t^{d,i}
        \right)$
        \Comment{Eq.~\ref{eq:sensing_policy_update}}

        \State update $\pi_{\theta_a}$ using the objective
        with $A_t^a$

        \State update $\pi_{\theta_z}$ using the objective
        with $A_t^{z,i}$

    \EndFor

\EndFor

\end{algorithmic}
\end{algorithm}

For the reported experiments, $H=16$, $\alpha=0.7$, $\beta=0.3$, and the counterfactual baseline uses a uniform reference distribution over the available sensing modes.  Terminal transitions are excluded from sensing-policy normalization and loss terms.  The sensing critic predicts all modes in one forward pass, but only the value of the sampled mode is regressed to the realized delayed return.  Because alternative modes are evaluated counterfactually by $Q_z$, the baseline requires no additional environment transitions.

\section{Baseline Implementation Details}
\label{app:baseline_details}

All trainable baselines use the same recurrent MAPPO backbone, training budget, seed set, and checkpoint-selection protocol as CASA.  They differ only in how the sensing variable is chosen or parameterized.

\paragraph{Fixed Narrow/Middle/Wide}
The policy exposes only the task-action space.  A wrapper injects the same prescribed sensing mode for every agent and time step.  The selected mode still controls the next observation, so the temporal semantics match CASA.

\paragraph{Uniform Random}
Each agent samples a sensing level independently and uniformly at every step, including initialization.  Only sensing is randomized; task actions remain those of recurrent MAPPO.  In the three-level environments the probability of each mode is $1/3$.

\paragraph{1-head}
A single categorical head predicts a joint action over the Cartesian product $\mathcal A\times\mathcal Z$.  This provides no architectural separation between task and sensing decisions and is trained with the ordinary MAPPO advantage.

\paragraph{2-head}
Task-action and sensing logits are produced by separate heads from a shared recurrent feature.  Their broadcast sum defines a categorical distribution over $\mathcal A\times\mathcal Z$.  Both heads are therefore optimized by the same task-return MAPPO objective, without CASA's delayed sensing critic or counterfactual advantage.

\paragraph{SUGARL~\cite{activevisionRL}}
We adapt SUGARL to the same factorized recurrent policy.  A self-prediction network receives consecutive observations and predicts the selected task action.  Its probability assigned to the realized action supplies the intrinsic sensing signal, after normalization and the same validity mask.  This tests whether predictability-driven sensing is sufficient without explicitly estimating delayed task utility.

\paragraph{DSR~\cite{liao2025dsr}}
DSR is paired with the same MAPPO task learner and selects a sensing range at the beginning of each episode using its range-selection rule.  The chosen range is held fixed for the remainder of that episode.  The controller changes only the observation sensor and receives no privileged environment state; unlike CASA, it cannot adapt sensing within an episode.

For all baselines, action availability is applied to task-action logits before the joint encoding.  No method receives the sensing choice early enough to condition the current task action on information that has not yet been observed.

\section{Full Situation-Dependent Sensing Results}
\label{app:situation_results}

We quantify the dependence between sensing and five context partitions: normalized episode phase (EP), task-semantic phase (SP), nearest-target distance (D), task-relevant action availability (AA), and uncertainty (U).  Normalized mutual information (NMI) measures dependence between the discrete context and sensing mode.  Jensen--Shannon (JS) divergence measures the deviation of each context-conditioned sensing distribution from the marginal distribution.  Table~\ref{tab:full_context_nmi} reports CASA's NMI and, in parentheses, its difference from the stronger of the one-head and two-head baselines.

\begin{table}[!htbp]
\centering
\caption{Situation-dependent sensing. Values are NMI; parentheses give
$\Delta$NMI relative to $\max$(one-head, two-head).}
\label{tab:full_context_nmi}
\small
\begin{adjustbox}{max width=\linewidth}
\begin{tabular}{llccccc}
\toprule
Version & Benchmark & EP & D & AA & U & SP \\
\midrule

\multirow{4}{*}{RDF}
& SMAX(s)
& .023 ($-.008$)
& .023 ($-.005$)
& .056 ($+.038$)
& .073 ($+.043$)
& .075 ($+.030$) \\

& SMAX(h)
& .024 ($+.016$)
& .026 ($+.002$)
& .055 ($+.033$)
& .075 ($+.068$)
& .075 ($+.046$) \\

& LBF
& .000 ($-.004$)
& .027 ($+.024$)
& .001 ($-.001$)
& .008 ($+.007$)
& .070 ($+.064$) \\

& PP
& .030 ($+.023$)
& .037 ($+.030$)
& .000 ($-.001$)
& .012 ($+.007$)
& .190 ($+.144$) \\

\midrule

\multirow{4}{*}{Noisy}
& SMAX(s)
& .013 ($-.012$)
& .033 ($-.002$)
& .007 ($-.006$)
& .002 ($-.008$)
& .021 ($-.003$) \\

& SMAX(h)
& .025 ($+.015$)
& .040 ($+.032$)
& .020 ($+.009$)
& .029 ($+.019$)
& .030 ($+.015$) \\

& LBF
& .010 ($+.006$)
& .032 ($+.028$)
& .026 ($+.025$)
& .015 ($+.012$)
& .039 ($+.036$) \\

& PP
& .006 ($+.002$)
& .010 ($-.009$)
& .000 ($-.000$)
& .024 ($-.055$)
& .027 ($-.053$) \\

\bottomrule
\end{tabular}
\end{adjustbox}
\end{table}

The strongest and most consistent effects occur for uncertainty and semantic phase in SMAX(s) and SMAX(h), semantic phase in PP, and distance/semantic phase in LBF. The full JS values are reported in Table~\ref{tab:js_context} and these statistics are computed from diagnostic rollouts for CASA, 1-head, and 2-head.

\begin{table}[!htbp]
\centering
\caption{Jensen--Shannon (JS) divergence between sensing actions and the five
phase/context partitions. Higher values indicate larger differences in
sensing distributions across context bins.}
\label{tab:js_context}
\small
\begin{adjustbox}{max width=\linewidth}
\begin{tabular}{llccccc}
\toprule
Version & Benchmark & EP & D & AA & U & SP \\
\midrule

\multirow{4}{*}{RDF}
& SMAX(s) & .0061 & .0061 & .0174 & .0196 & .0224 \\
& SMAX(h) & .0069 & .0066 & .0173 & .0197 & .0224 \\
& LBF     & .0000 & .0026 & .0001 & .0008 & .0074 \\
& PP      & .0075 & .0089 & .0001 & .0032 & .0461 \\

\midrule

\multirow{4}{*}{Noisy}
& SMAX(s) & .0034 & .0090 & .0018 & .0005 & .0058 \\
& SMAX(h) & .0055 & .0091 & .0042 & .0066 & .0067 \\
& LBF     & .0012 & .0034 & .0029 & .0016 & .0042 \\
& PP      & .0016 & .0025 & .0001 & .0059 & .0069 \\

\bottomrule
\end{tabular}
\end{adjustbox}
\end{table}

\section{Role Analysis Details}
\label{app:role_analysis}

Roles are inferred post hoc from behavioral and contextual features collected
from evaluation rollouts; no role labels are provided to the policy during
training or execution. For each agent instance, defined as an agent within a
scenario and evaluation run, we construct the feature vector
\begin{equation}
\mathbf{x}_i
=
[
\bar{d}_i,
\rho_i^{\mathrm{vis}},
\rho_i^{\mathrm{avail}},
\rho_i^{\mathrm{act}},
\rho_i^{\mathrm{unc}}
],
\end{equation}
where $\bar{d}_i$ is the mean distance to the nearest target, and the remaining
terms denote target visibility, action availability, target-related action,
and uncertainty rates, respectively. Consistent with Section~\ref{sec:exp_situation},
target visibility and uncertainty are computed using a fixed reference sensing
mode $z^{\mathrm{ref}}$, corresponding to the environment-default middle sensing
configuration, independently of the sensing mode selected by the evaluated
policy. Specifically, uncertainty indicates that a relevant target is outside
the reference sensing range or that its identity is ambiguous under the
reference configuration.

For each benchmark--method pair, the standardized feature vectors are clustered
into three groups. Each agent instance is standardized within its scenario and
assigned to the nearest cluster centroid. We interpret the resulting clusters
as search/scout, approach/support, and engagement/executor roles based on their
behavioral profiles. Search/scout is characterized by larger target distance
and uncertainty, approach/support by decreasing distance and sustained
visibility, and engagement/executor by high action availability and
target-related action frequency. These labels are used only for post-hoc
analysis and are not provided during training.

Using the NMI defined in Section~\ref{sec:exp_situation}, we measure agent- and
role-level specialization as
\begin{equation}
\begin{aligned}
\mathrm{AgentNMI} &= \mathrm{NMI}(\mathrm{ID},Z), \\
\mathrm{RoleNMI} &= \mathrm{NMI}(\mathrm{Role},Z),
\end{aligned}
\end{equation}
where $\mathrm{ID}$, $\mathrm{Role}$, and $Z$ denote agent identity, inferred
role, and sensing mode, respectively. AgentNMI captures differences across
individual agents, whereas RoleNMI measures the association between sensing
choices and inferred task roles.

\section{Full Agent and Role Specialization Results}
\label{app:role_results}

\begin{table}[!htbp]
\centering
\caption{AgentNMI / RoleNMI for 1-head, 2-head, and CASA.
}
\label{tab:full_role_nmi}
\small
\begin{adjustbox}{max width=\linewidth}
\begin{tabular}{llccc}
\toprule
Version & Benchmark & 1-head & 2-head & CASA \\
\midrule

\multirow{4}{*}{RDF}
& SMAX(s) & .046/.038 & .051/.020 & .054/.109 \\
& SMAX(h) & .032/.011 & .062/.090 & .043/.098 \\
& LBF     & .004/.027 & .005/.010 & .047/.122 \\
& PP      & .091/.003 & .061/.008 & .361/.038 \\

\midrule

\multirow{4}{*}{Noisy}
& SMAX(s) & .035/.048 & .031/.077 & .036/.064 \\
& SMAX(h) & .016/.002 & .020/.028 & .067/.182 \\
& LBF     & .005/.002 & .011/.007 & .037/.018 \\
& PP      & .088/.020 & .195/.007 & .100/.007 \\

\bottomrule
\end{tabular}
\end{adjustbox}
\end{table}

CASA achieves the highest RoleNMI in six of eight settings: RDF SMAX(s),
RDF SMAX(h), RDF LBF, RDF PP, Noisy SMAX(h), and Noisy LBF.
The strongest role-aligned specialization appears in Noisy SMAX(h)
(RoleNMI .182), RDF LBF (.122), RDF SMAX(s) (.109), and RDF SMAX(h)
(.098). RDF PP instead shows strong identity specialization
(AgentNMI .361) with weaker role dependence (.038). In Noisy SMAX(s)
and Noisy PP, the 2-head or 1-head baseline achieves higher RoleNMI.

\begin{table}[!htbp]
\centering
\caption{Illustrative CASA role-conditioned sensing-mode frequencies
$P(N/M/W\mid \mathrm{Role})$ from seed-0 diagnostic rollouts.}
\label{tab:casa_role_modes}
\small
\begin{adjustbox}{max width=\linewidth}
\begin{tabular}{lllccc}
\toprule
Version & Benchmark & Role & N & M & W \\
\midrule

\multirow{9}{*}{RDF}

& \multirow{3}{*}{SMAX(s)}
& Search   & .43 & .08 & .49 \\
& & Approach & .12 & .42 & .46 \\
& & Engage   & .06 & .37 & .57 \\

& \multirow{3}{*}{SMAX(h)}
& Search   & .37 & .48 & .15 \\
& & Approach & .14 & .40 & .45 \\
& & Engage   & .03 & .12 & .85 \\

& \multirow{3}{*}{PP}
& Search   & .55 & .39 & .06 \\
& & Approach & .65 & .33 & .02 \\
& & Catch    & .63 & .19 & .18 \\

\midrule

\multirow{3}{*}{Noisy}
& \multirow{3}{*}{LBF}
& Search   & .91 & .08 & .00 \\
& & Approach & .87 & .12 & .00 \\
& & Execute  & .79 & .20 & .01 \\

\bottomrule
\end{tabular}
\end{adjustbox}
\end{table}

The conditional distributions show that sensing specialization is
benchmark-dependent. For example, RDF SMAX(h) engagement strongly favors wide
sensing, whereas Noisy LBF remains predominantly narrow across roles but shifts
some probability toward middle sensing during execution. Thus, the key finding
is a structured redistribution of sensing choices across roles rather than a
universal pattern such as ``search wide, execute narrow.''

\section{Sensing-Policy Transfer Details}
\label{app:transfer_details}

This intervention separates sensing quality from co-adaptation of the task actor.  We first train an independent recurrent MAPPO task actor while every agent receives a uniformly sampled sensing mode.  During evaluation, its parameters and recurrent update are frozen.  We then replace only the source of $z_t$: fixed N, fixed M, fixed W, uniform random, or the sensing actor extracted from a separately trained CASA checkpoint.  Checkpoint seed, scenario, episode seed, task actor, and number of evaluation episodes are paired across conditions.

\begin{table}[!htbp]
\centering
\caption{Policy-decoupled evaluation with a fixed random-trained task actor. Mean $\pm$ sample standard deviation over five seeds after averaging scenarios within each seed.}
\label{tab:transfer_full}
\small
\begin{tabular}{llccccc}
\toprule
Benchmark & Metric & N & M & W & Random & CASA sensing \\
\midrule
RDF SMAX(s) & win rate & $.118\pm.023$ & $.350\pm.064$ & $.437\pm.038$ & $.295\pm.040$ & $.403\pm.060$ \\
RDF SMAX(h) & win rate & $.016\pm.009$ & $.148\pm.018$ & $.217\pm.022$ & $.229\pm.014$ & $.193\pm.039$ \\
Noisy SMAX(h) & win rate & $.335\pm.026$ & $.612\pm.019$ & $.577\pm.040$ & $.614\pm.021$ & $.585\pm.038$ \\
Noisy SMAX(s) & win rate & $.448\pm.111$ & $.667\pm.100$ & $.669\pm.097$ & $.652\pm.086$ & $.663\pm.081$ \\
RDF LBF & success & $.020\pm.007$ & $.022\pm.006$ & $.022\pm.004$ & $.231\pm.013$ & $.055\pm.019$ \\
Noisy LBF & success & $.006\pm.003$ & $.056\pm.007$ & $.039\pm.014$ & $.519\pm.036$ & $.088\pm.040$ \\
RDF PP & success & $.526\pm.066$ & $.562\pm.031$ & $.481\pm.090$ & $.733\pm.070$ & $.686\pm.049$ \\
Noisy PP & success & $.716\pm.035$ & $.811\pm.041$ & $.784\pm.073$ & $.878\pm.044$ & $.867\pm.033$ \\
\bottomrule
\end{tabular}
\end{table}

The transferred CASA sensing policy outperforms all fixed sensing strategies
in RDF LBF, Noisy LBF, RDF PP, and Noisy PP. It also exceeds fixed narrow
and middle sensing in RDF SMAX(s) and RDF SMAX(h), fixed narrow and wide
sensing in Noisy SMAX(h), and fixed narrow sensing in Noisy SMAX(s).
However, CASA does not outperform the best fixed strategy in every SMAX setting.

\section{Information Gain and Task Performance}
\label{app:information_gain_task_performance}

\begin{table}[!htbp]
\centering
\small
\setlength{\tabcolsep}{5pt}
\caption{Information-gain-based and task-based sensing in a two-seed development study. Success and coverage are percentages.}
\label{tab:information_gain_task_performance}
\begin{adjustbox}{max width=\linewidth}
\begin{tabular}{llrrrr}
\toprule
Environment & Method & Success & Task return & Coverage & $U_{\mathrm{res}}$ \\
\midrule
SMAX \texttt{3m} & IG-only & 71.88 & 1.6698 & 39.89 & 13.65 \\
                 & CASA    & 71.88 & 1.6781 & 33.54 & 7.87 \\
\midrule
LBF  \texttt{8x8}            & IG-only & 0.00 & 0.0864 & 99.99 & 90.16 \\
                 & CASA    & 6.25 & 0.1805 & 97.70 & 43.51 \\
\bottomrule
\end{tabular}
\end{adjustbox}
\end{table}

We compare sensing guided by predicted information gain with sensing guided by task return. The IG-only variant learns to select observations that improve a model's prediction of the physical state, while CASA trains its sensing critic using delayed task returns. The task policy retains its task-reward objective in both cases.

\subsection{Experimental Setup}
This two-seed development study uses SMAX \texttt{3m} and LBF with three agents and three foods on an $8\times8$ grid. The IG target is a learned Gaussian log-density gain,
\begin{equation}
g_t=\frac{1}{d_s}\log
\frac{q_{\mathrm{post}}(S_{t+1}\mid h_t,z_t,O_{t+1})}
     {q_{\mathrm{prior}}(S_{t+1}\mid h_t,z_t)},
\label{eq:information_gain_proxy}
\end{equation}
where $d_s$ is the physical-state dimension, $h_t$ is recurrent history, and $z_t$ is the sensing mode. Only the posterior receives the next observation. Both densities are fitted by negative log likelihood; the IG-only sensing critic predicts $g_t$ for the selected mode, and its counterfactual advantage trains the sensing policy. The deployed policy uses local history. A quarter of the environment streams are held out from density and gain-critic fitting for diagnostics.

Coverage is the pooled fraction of valid target opportunities observed by at least one agent over the evaluation window. Resource use $U_{\mathrm{res}}$ is the episode cumulative, agent-averaged sensing rate, with narrow, middle, and wide modes assigned $0$, $0.5$, and $1$. Task return and resource use are averaged over completed episodes.

\subsection{Results}
Table~\ref{tab:information_gain_task_performance} summarizes the comparison. In SMAX, IG-only increases coverage from $33.54\%$ to $39.89\%$ and resource use from $7.87$ to $13.65$, while both methods achieve a $71.88\%$ win rate. CASA has a slightly higher task return. In LBF, IG-only attains nearly complete coverage but no successful episodes. CASA achieves $6.25\%$ success and a task return of $0.1805$, compared with $0.0864$ for IG-only, while using less than half its normalized sensing resources. Thus, the higher coverage of IG-only accompanies equal or lower task performance in these two settings.

\section{Task Performance with Sensing Costs}
\label{app:task_performance_sensing_costs}

\begin{table}[!htbp]
\centering
\small
\setlength{\tabcolsep}{4pt}
\caption{Selected scenario--cost results: win rate (\%) and CASA's difference from the better baseline (percentage points). Differences are calculated before rounding the displayed means.}
\label{tab:task_performance_sensing_costs}
\begin{adjustbox}{max width=\linewidth}
\begin{tabular}{lccccc}
\toprule
Scenario & $\lambda$ & CASA & 1-head & 2-head & Difference \\
\midrule
\texttt{2s3z} & 0.01 & $93.91\pm4.22$ & $89.38\pm4.01$ & $92.97\pm2.14$ & $+0.94$ \\
\texttt{3m} & 0.10 & $32.19\pm4.15$ & $32.03\pm2.28$ & $31.09\pm2.56$ & $+0.16$ \\
\texttt{smacv2\_20\_units} & 0.10 & $5.94\pm3.15$ & $5.00\pm1.42$ & $4.38\pm1.42$ & $+0.94$ \\
\texttt{3s\_vs\_5z} & 0.50 & $2.97\pm2.78$ & $2.19\pm3.42$ & $1.88\pm1.42$ & $+0.78$ \\
\texttt{10m\_vs\_11m} & 0.50 & $0.31\pm0.43$ & $0.16\pm0.35$ & $0.16\pm0.35$ & $+0.16$ \\
\bottomrule
\end{tabular}
\end{adjustbox}
\end{table}

We examine task performance when acquiring a wider observation incurs an explicit cost.

\subsection{Experimental Setup}
The range-sensing environment provides narrow, middle, and wide modes with radii $0.5$, $1$, and $2$ times the native sight range. Their normalized resource rates are $\rho(z)\in\{0,0.5,1\}$. Let $b_t^i$ indicate whether agent $i$ is alive before step $t$. For a team of $N$ agents, episode resource use and net return are
\begin{equation}
U_{\mathrm{res}}=\sum_t\frac{1}{N}\sum_{i=1}^{N}
b_t^i\rho(z_t^i),
\qquad
R_{\mathrm{net}}=R_{\mathrm{task}}-\lambda U_{\mathrm{res}}.
\label{eq:cost_aware_resource}
\end{equation}
The selected mode is charged on every active transition, including the terminal transition. This cost is subtracted from the reward used for policy training. CASA's sensing target combines the immediate sensing cost with delayed net return, so that its sensing critic accounts for both when assigning credit.

All reported conditions are retrained with their specified positive cost coefficient, using five seeds. Table~\ref{tab:task_performance_sensing_costs} reports five selected scenario--cost settings from the cost sweep; methods within each row share the same $\lambda$. Values are the mean and sample standard deviation over the five training seeds. Win rate uses the environment's task-success criterion.

\subsection{Results}
CASA has the highest mean win rate in each reported setting. On \texttt{2s3z} at $\lambda=0.01$, it reaches $93.91\%$, exceeding 1-head by $4.53$ percentage points and 2-head by $0.94$ points. At $\lambda=0.1$, the margin over the better baseline is $0.94$ points on \texttt{smacv2\_20\_units} and $0.16$ points on \texttt{3m}. At $\lambda=0.50$, the corresponding margins are $0.78$ points on \texttt{3s\_vs\_5z} and $0.16$ points on \texttt{10m\_vs\_11m}.

\section{JaxRobotarium Training and Robotarium Deployment}
\label{app:robotarium_details}

We study sim-to-real adaptive sensing in a predator--prey task with three differential-drive robots and one virtual moving prey.  Policies are trained in JaxRobotarium\cite{jain2025jaxrobotarium} and exported for execution on the Robotarium\cite{wilson2020robotarium} platform.  Each policy step selects one of six task actions (stay, up, down, right, left, catch) and one of three range sensors.  The deployed sensor radii are 1.5, 1.8, and 2.1 in Robotarium workspace coordinates, with sensing labels $N$, $M$, and $W$.  The selected mode controls the next observation and does not alter motion or the tag condition.

The reference deployment uses a 300-step horizon, task displacement 0.2 per policy update, five low-level Robotarium control updates per policy decision, tag radius 0.4, and prey displacement 0.05.  The working arena is the rectangle $[-1.6,1.6]\times[-1.0,1.0]$.  The moving prey retargets every 10--18 steps.  Robot velocities are produced by the Robotarium unicycle position controller and passed through a boundary-aware barrier certificate with safety radius 0.12.

\section{Detailed Experimental Results}
\label{sec:appendix_detailed_results}

To complement the aggregated results in
Table~\ref{tab:main_results}, we provide scenario-wise learning curves for all
evaluated benchmarks and sensing variants. Each curve shows performance as a
function of environment steps for an individual scenario. We use win rate for
SMAX(s) and SMAX(h), and success rate for LBF and PP. The curves compare CASA
with fixed sensing strategies, Random, 1-head, 2-head, SUGARL, and DSR. Each
curve shows the mean over five independent seeds, with shaded regions indicating
the corresponding standard deviation.

\begin{figure}[p]
    \centering

    \includegraphics[width=0.85\linewidth,height=0.38\textheight,keepaspectratio]
    {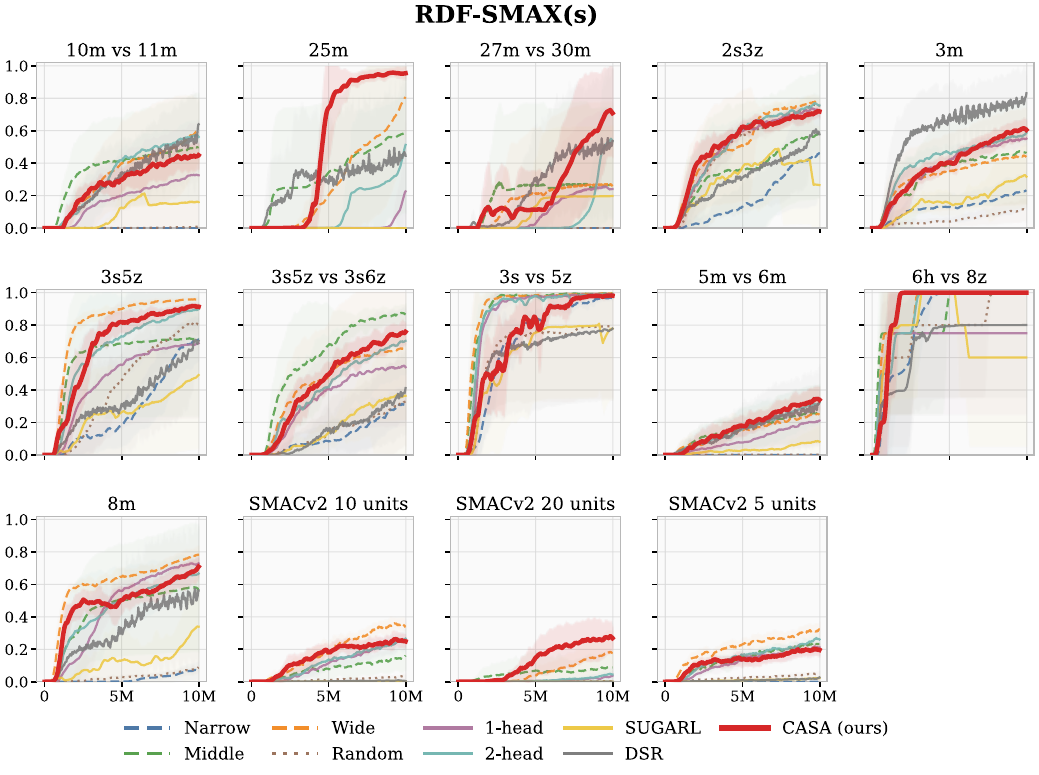}

    \vspace{5mm}

    \includegraphics[width=0.85\linewidth,height=0.38\textheight,keepaspectratio]
    {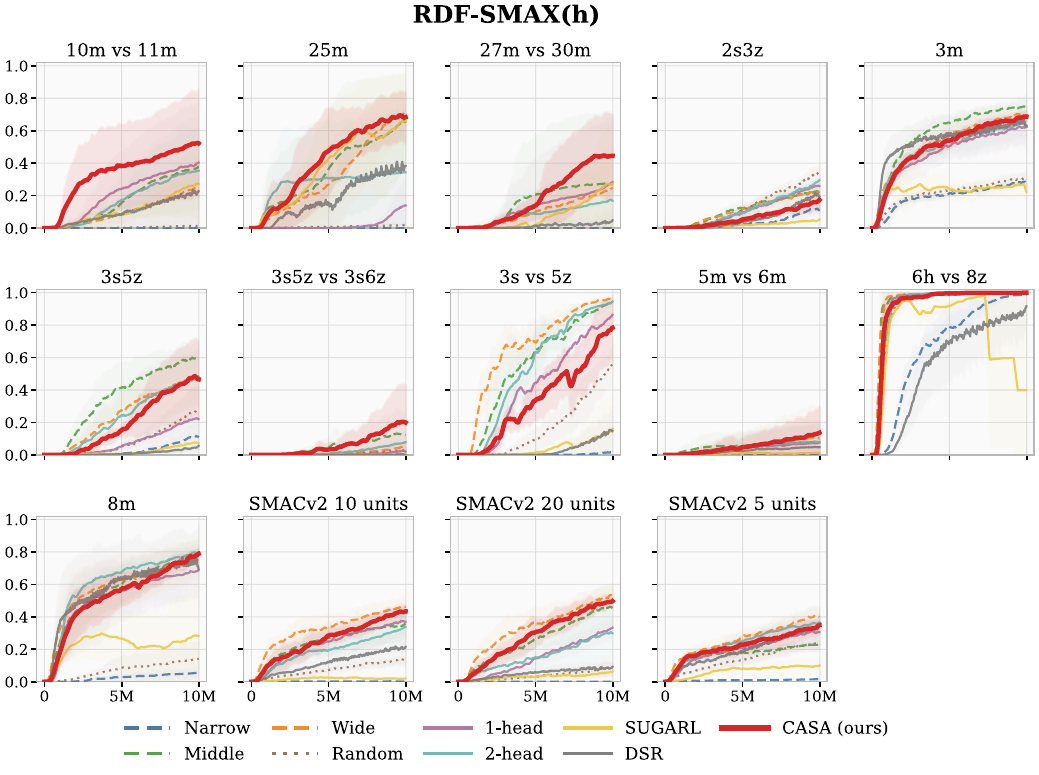}

    \caption{Scenario-wise learning curves for the RDF variant.
    \textbf{Top:} SMAX(s).
    \textbf{Bottom:} SMAX(h).
    Performance is measured by win rate over environment steps.}
    \label{fig:app_rdf_smax}
\end{figure}

\begin{figure}[p]
    \centering

    \includegraphics[width=0.85\linewidth]
    {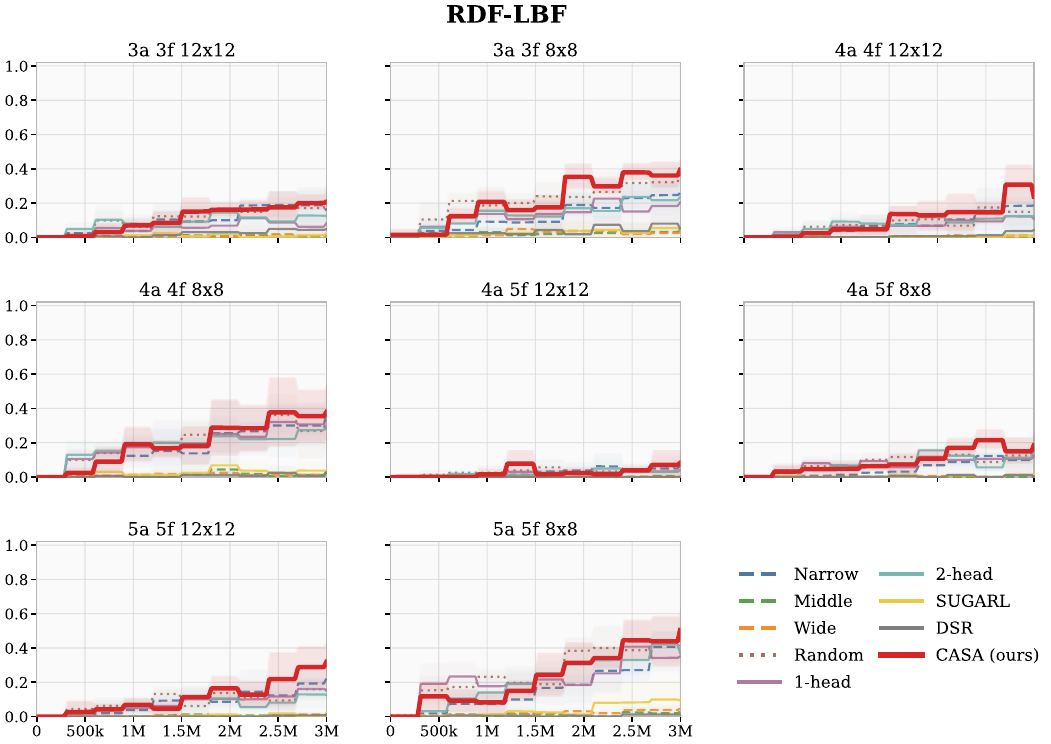}

    \vspace{5mm}

    \includegraphics[width=0.85\linewidth]
    {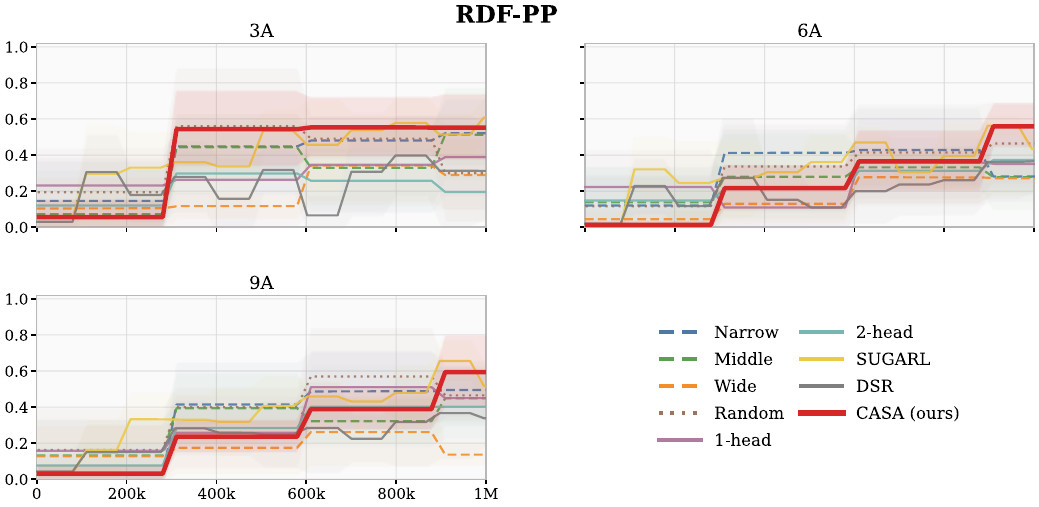}

    \caption{Scenario-wise learning curves for the RDF variant.
    \textbf{Top:} LBF.
    \textbf{Bottom:} PP.
    Performance is measured by success rate over environment steps.}
    \label{fig:app_rdf_lbf_pp}
\end{figure}

\begin{figure}[p]
    \centering

    \includegraphics[width=0.85\linewidth,height=0.38\textheight,keepaspectratio]
    {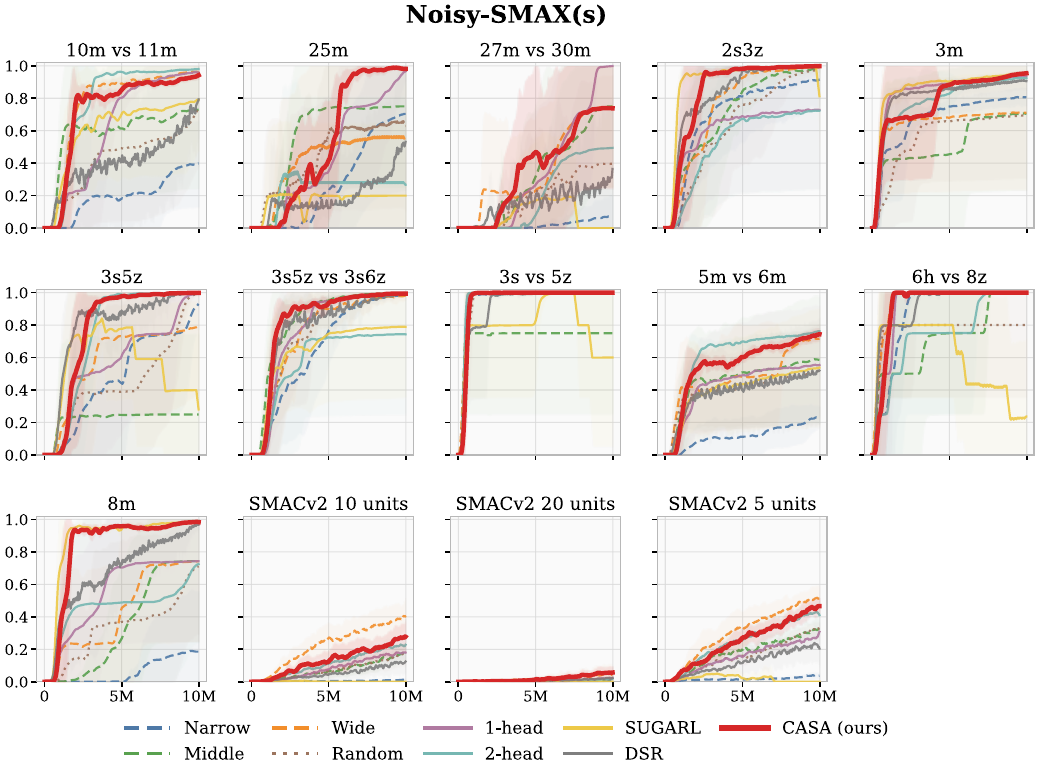}

    \vspace{5mm}

    \includegraphics[width=0.85\linewidth,height=0.38\textheight,keepaspectratio]
    {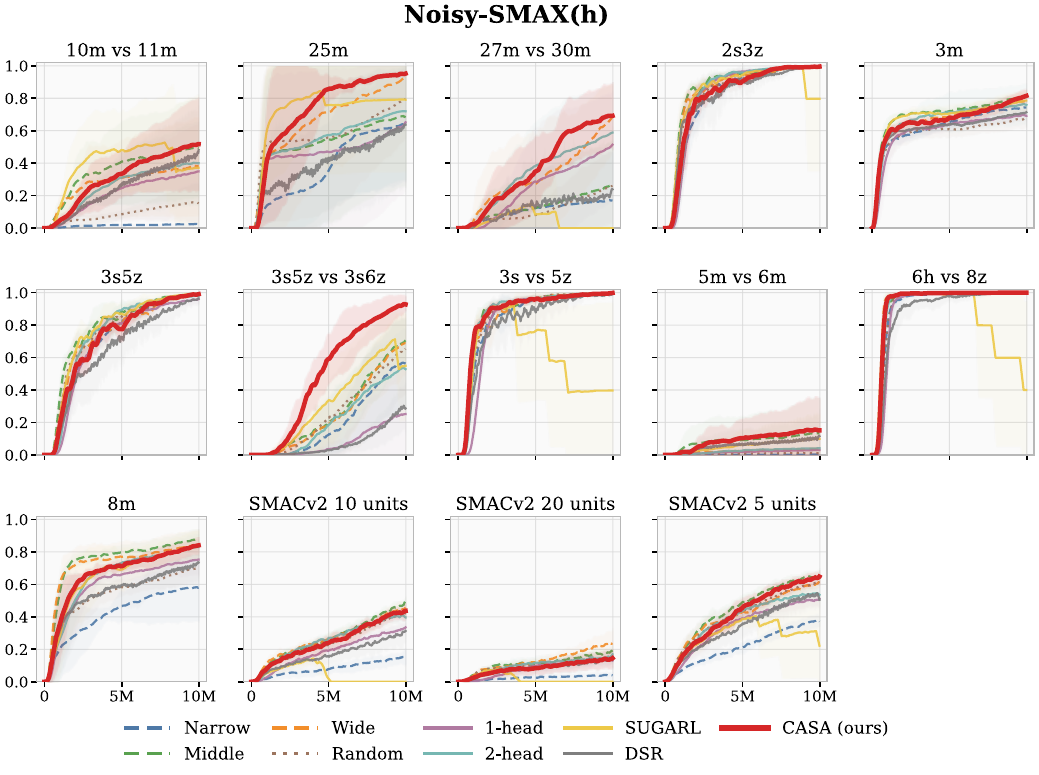}

    \caption{Scenario-wise learning curves for the Noisy variant.
    \textbf{Top:} SMAX(s).
    \textbf{Bottom:} SMAX(h).
    Performance is measured by win rate over environment steps.}
    \label{fig:app_noisy_smax}
\end{figure}

\begin{figure}[p]
    \centering

    \includegraphics[width=0.85\linewidth]
    {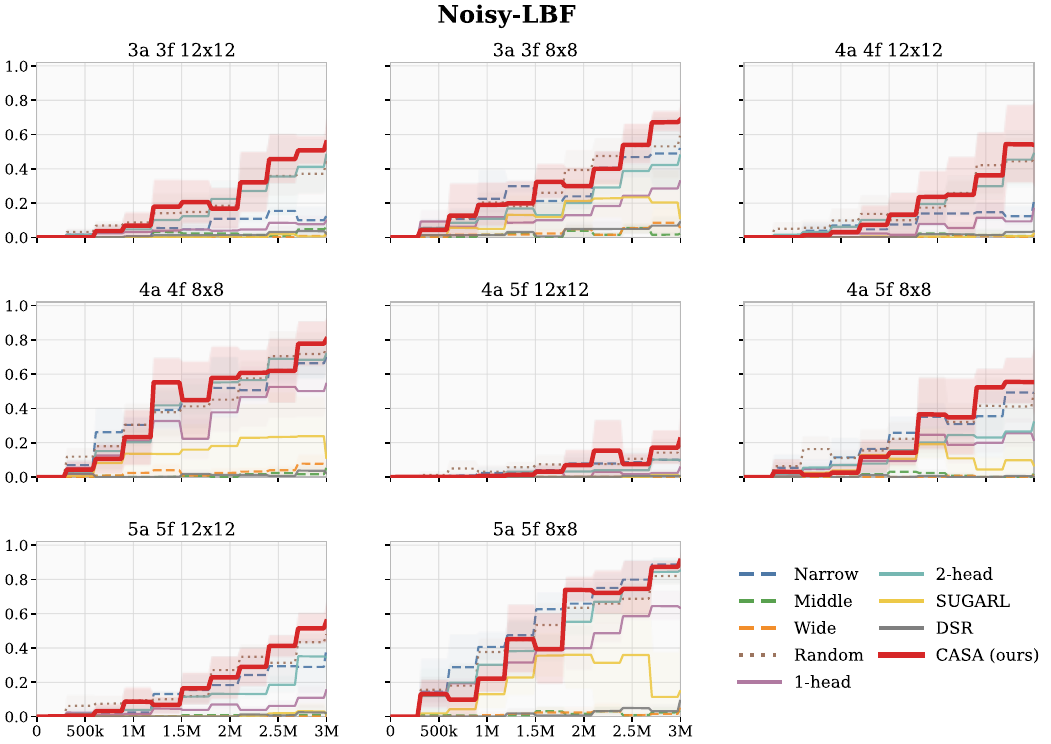}

    \vspace{5mm}

    \includegraphics[width=0.85\linewidth]
    {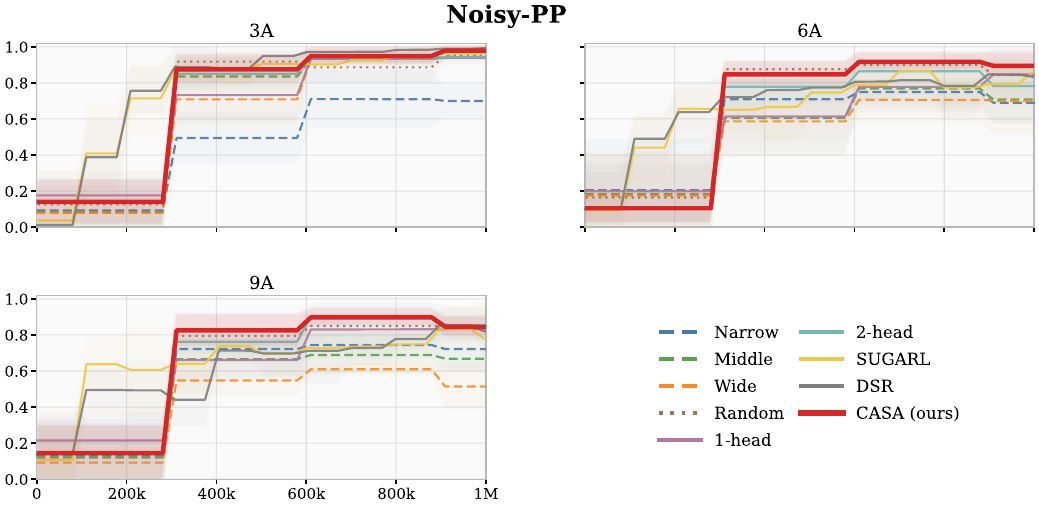}

    \caption{Scenario-wise learning curves for the Noisy variant.
    \textbf{Top:} LBF.
    \textbf{Bottom:} PP.
    Performance is measured by success rate over environment steps.}
    \label{fig:app_noisy_lbf_pp}
\end{figure}

\end{document}